\pdfoutput=1
\documentclass[10pt,letterpaper]{article}
\usepackage{arxiv-style}
\arxivbalancepage{14}

\newcommand{\manuscripttitle}[1]{Pretrained Vision Transformers for Wood Microscopy#1via Masked Siamese Networks}
\icmltitlerunning{\manuscripttitle{\space}}

\begin{document}
\twocolumn[
  \icmltitle{\manuscripttitle{\texorpdfstring{\\}{ }}}
  \begin{icmlauthorlist}
    \icmlauthor{Ryuji Yamaguchi}{agriculture,corresponding}\arxivorcid{0009-0002-3805-551X}\quad
    \icmlauthor{Miyuki Matsuo-Ueda}{agriculture}\arxivorcid{0000-0002-4149-302X}\quad
    \icmlauthor{Suyako Tazuru}{rish}\arxivorcid{0000-0003-3421-5061}\quad
    \icmlauthor{Shuoye Chen}{rish,akita}\arxivorcid{0000-0001-6950-1856}
    \par\vspace{0.4em}
    \arxivaffiliation{agriculture}{Graduate School of Agriculture, Kyoto University, Japan}\par
    \arxivaffiliation{rish}{Research Institute for Sustainable Humanosphere, Kyoto University, Japan}\par
    \arxivaffiliation{akita}{Institute of Wood Technology, Akita Prefectural University, Japan}
    \arxivprojectlinks
      {https://huggingface.co/mantis-ryuji/woodmicrossl}{Weights}
      {https://github.com/Mantis-Ryuji/WoodMicroSSL-FewShot}{Code}
  \end{icmlauthorlist}
  \vskip 0.18in
  \begin{abstract}
    \noindent Identifying species directly from timber helps verify species declarations in international trade and supports legitimate trade. Yet no dedicated foundation model has been publicly available for light micrographs of wood.
Using Masked Siamese Networks (MSN) on approximately 100,000 micrographs, we pretrained a Vision Transformer (ViT-S/16) from scratch (MSN-W) and continued pretraining its ImageNet-pretrained counterpart (MSN-G) to obtain MSN-GW.
With all encoders frozen, we compared representations from both models, five general-purpose ViT-S/16 vision foundation models (MoCo v3, MAE, iBOT, MSN-G, DINOv3), and larger encoders (ViT-B/16, ViT-L/16).
On XDD\_015 (Kyoto University's Xylarium Digital Database), \emph{Extreme Low-Shot} linear probing used one transverse micrograph per reference tree to classify micrographs from held-out trees of the same taxa.
With one reference tree per taxon (73 species-level taxa), MSN-GW achieved 42.26\% Top-1 and 84.88\% Top-5 Balanced Accuracy. Across sizes, MSN-G ViT-L/16 led general-purpose encoders on both metrics (39.92\%, 77.14\%).
At each shot count (1, 2, 5), MSN-GW led all 20 encoder variants in mean Top-5 Balanced Accuracy.
We designed a cross-magnification specimen retrieval task for ArchiWood's Anatomy collection (one correct match among 110 candidate specimens).
Six ordered query--gallery magnification pairs ($40\times$, $100\times$, $200\times$) per plane (transverse, radial, tangential) yielded 18 equally weighted configurations.
MSN-W led all encoders (30.54\% Top-1 Accuracy, 54.95\% Top-5 Accuracy), exceeding the best general-purpose scores by 14.63 and 20.51 percentage points, respectively.
These results suggest wood-specific pretraining benefits both downstream tasks.
On \href{https://huggingface.co/mantis-ryuji/woodmicrossl}{Hugging Face}, we release the first publicly available weights for vision backbones pretrained on light micrographs of wood via self-supervised learning.
\par
  \end{abstract}
]
\arxivcorrespondence{Ryuji Yamaguchi}{ryuji0801yama@icloud.com}

\section{Introduction}
\label{sec:introduction}

Illegal logging harms forest biodiversity, and illegally sourced timber undermines fair competition with legally harvested wood~\citep{greencarbon2012}.
To keep illegally sourced timber out of international trade, timber-consuming countries have introduced rules requiring businesses to establish which species they import or sell and where the timber was harvested.
Under Japan's amended Clean Wood Act, which took effect in April 2025, Type~I wood-related businesses that first place timber on the domestic market must collect information including the species and area of harvest and verify that the timber was legally harvested~\citep{cleanwoodjapan}.
The EU Deforestation Regulation lists common names and full scientific names among the information to be collected for products containing wood. It also provides for the use of anatomical analysis to identify species when authorities check products against their documentation~\citep[Arts.~9 and~18]{eudr2023}.
In 2026, authorities at the Port of Santos in Brazil stopped the export of a cargo declared as sawn eucalyptus after an examination identified approximately 13 tonnes of \emph{Dalbergia decipularis}, a species listed in Appendix~II of the Convention on International Trade in Endangered Species of Wild Fauna and Flora (CITES), mixed with the eucalyptus~\citep{receitafederal2026santos}.
Accurate species identification from the timber itself can reveal discrepancies in declarations and help prevent timber subject to trade controls from entering international markets under another species name.

When checking a species declaration against a log or a piece of sawn timber, an examiner no longer has access to diagnostic features such as leaves and flowers.
Instead, wood anatomists prepare thin sections for microscopy and compare the anatomical features visible in the thin sections and their spatial arrangement with those in reference specimens of known identity~\citep{hwang2021}.
Recognizing which combinations of features distinguish one species from another requires specialized knowledge and experience, and few experts can identify wood from a wide range of species.
If a machine learning model can rank candidate species from light micrographs of wood, an examiner can begin by comparing the unknown wood with reference specimens of the highest-ranked species.
Variation in these micrographs, however, reflects anatomical differences among species, variation among trees of the same species, and differences in imaging conditions such as the choice of field of view and magnification.
If particular trees or imaging conditions are overrepresented for certain species in the training data, spurious correlations can arise between species labels and image features specific to those trees or conditions.
A classifier that relies on these correlations may misidentify wood from the same species when the source tree or the imaging conditions change~\citep{rosadasilva2022}.
Supervised training of a robust classifier that does not rely on these spurious correlations requires a dataset that captures variation among trees of the same species and across imaging conditions.
Building such a dataset, however, entails collecting specimens from multiple reliably identified trees of each target species, preparing thin sections from each tree, and imaging several fields of view at different magnifications.
Assembling such a collection across many species takes considerable time and effort~\citep{hwang2021}.

Given the cost of collecting these data, we turned to existing micrographs of diverse wood species in specimen collections and public databases.
One could use these micrographs and their species labels to train a supervised classifier for the species represented in the collections.
Such a classifier would need to be updated each time a user added a new species, and it would be impractical to assemble training data in advance that capture variation across trees and imaging conditions for every species a user might encounter.
Our aim was to learn transferable representations for light micrographs of wood from these collections without using species labels during pretraining. We sought to capture anatomical features of wood in these representations so that users could apply them to taxa and tasks of their choice.
Depending on the downstream task, users could use the publicly released weights either to run the encoder as a frozen feature extractor or to initialize it for fine-tuning on their own data.
To evaluate these representations, we compared them with those from general-purpose vision foundation models on two downstream tasks, keeping all encoders frozen.
First, how well can a model use image features from a few reference trees to narrow the list of candidate species for held-out trees of the same taxa?
Second, can the model retrieve the same specimen across magnifications using micrographs of the same anatomical plane?

Our pretraining set comprised 102,031 micrographs from four sources. We used transverse-section micrographs of 77 commercial Central African timber species~\citep{africa2017data,rosadasilva2017} and micrographs from the Database of Japanese Woods at the Forestry and Forest Products Research Institute~\citep{ffprijwdb}, the microscopic image collection of the Federal University of Paran\'a's Forest Species Database (FSD~1.0)~\citep{martins2013}, and InsideWood~\citep{insidewood,wheeler2011,wheeler2020}.
Using Masked Siamese Networks (MSN)~\citep{assran2022msn}, we pretrained a Vision Transformer (ViT-S/16) from scratch on these micrographs to obtain MSN-W and continued pretraining the ImageNet-pretrained MSN-G on the same micrographs to obtain MSN-GW.
We compared the resulting representations with those of five general-purpose vision foundation models, namely MoCo~v3~\citep{chen2021mocov3}, MAE~\citep{he2022mae,xiao2023mae}, iBOT~\citep{zhou2022ibot}, MSN-G~\citep{assran2022msn}, and DINOv3~\citep{simeoni2026dinov3}.
We used ViT-S/16 throughout the primary comparison and included general-purpose ViT-B/16 and ViT-L/16 checkpoints in a supplementary comparison. We froze all encoders during downstream evaluation.
For species identification, we used XDD\_015 (hereafter XDD) from the Xylarium Digital Database for Wood Information Science and Education at Kyoto University's Research Institute for Sustainable Humanosphere~\citep{sugiyama2020xdd015}.
We adapted the MSN \emph{Extreme Low-Shot} protocol~\citep{assran2022msn} by selecting one transverse-section micrograph per reference tree and one, two, or five reference trees per taxon, so that the shot count corresponded to the number of reference trees.
For \emph{linear probing}, we trained only a linear classifier on the frozen features of the reference images and evaluated it on micrographs from held-out trees of the same taxa.
Using the Anatomy collection of ArchiWood~\citep{azizan2017archiwooddata,azizan2017archiwood}, we designed a cross-magnification specimen retrieval task.
Within each of the transverse, radial, and tangential planes, we evaluated both retrieval directions for every pair of magnifications drawn from $40\times$, $100\times$, and $200\times$.
For each query specimen, we ranked 110 candidate specimens in the same plane at the other magnification by cosine similarity. The single correct match was the specimen with the same accession number as the query.

With one reference tree for each of 73 species-level taxa in XDD, MSN-GW achieved 42.26\% Top-1 Balanced Accuracy and 84.88\% Top-5 Balanced Accuracy. Both exceeded the scores of all evaluated general-purpose models, including the larger checkpoints.
MSN-GW also achieved the highest mean Top-5 Balanced Accuracy with two and five reference trees per taxon (Table~\ref{tab:app-xdd-logistic-main-species}).
On ArchiWood, MSN-W achieved the highest Top-1 Accuracy (30.54\%) and Top-5 Accuracy (54.95\%) among the evaluated encoders when the 18 retrieval directions received equal weight (Table~\ref{tab:app-archiwood-overall}).
To our knowledge, we are the first to publicly release weights for a vision backbone pretrained by self-supervision on light micrographs of wood.
We hope these checkpoints will serve as a starting point for researchers working with light micrographs of wood.

\section{Related Work}
\label{sec:related-work}

Studies of species identification from light micrographs of wood have examined how well classifiers generalize to other trees of the same species.
\citet{rosadasilva2022} used micrographs of the transverse, radial, and tangential planes of wood from 77 species in the Democratic Republic of the Congo to examine how the choice of training and test sets affected estimates of accuracy.
When they concatenated image features from all three planes without image augmentation, accuracy was 66\% if images from the same tree could contribute to both training and evaluation. It fell to 30\% when they held out all images from one tree per species.
These results highlight the importance of splitting the images within each species by individual tree when evaluating performance on held-out trees.
Using convolutional neural networks pretrained on ImageNet to extract features from all three planes in the same dataset, \citet{zielinski2025} reported higher accuracy on held-out trees than \citet{rosadasilva2022}.

\citet{ravindran2020} released the weights of a XyloTron classifier trained on macroscopic images of transverse wood surfaces to distinguish 12 classes spanning 31 species.
A supervised classifier learns to predict a predefined set of classes, which limits how researchers can reuse the released classifier.
Because self-supervised pretraining draws its learning signal from the images themselves, a model can learn representations transferable to a range of downstream tasks without users having to specify the taxa of interest in advance.
For example, \citet{simeoni2026dinov3} used features from the frozen backbone of DINOv3, a general-purpose vision foundation model, to identify plant and animal species and retrieve images of the same landmark.
They also used the same frozen backbone for object detection to locate objects in an image and for supervised semantic segmentation to assign a class to each pixel.
If released publicly, the weights of a backbone pretrained by self-supervision on light micrographs of wood would likewise serve as a shared research resource.
Researchers working with different specimens or on different tasks could use these weights as a starting point for their own analyses.

\citet{zielinski2025} have already shown that features learned through pretraining on natural images are also useful for identifying wood species.
We therefore ask what benefits pretraining on light micrographs of wood offers for downstream transfer compared with using natural-image features directly.

\section{Materials and Methods}
\label{sec:materials-and-methods}

\subsection{Data for pretraining and downstream evaluation}
\label{sec:datasets}

\paragraph{Pretraining corpus.}
After quality control, we retained 102,031 light micrographs of wood from four sources for self-supervised pretraining (Table~\ref{tab:image-counts}).
We trained MSN-W and MSN-GW on the same corpus without using species labels during pretraining.
Figure~\ref{fig:app-pretraining-composition} shows the corpus composition. Appendix~\ref{app:data} describes image selection, preprocessing, and quality control.

\begin{arxivwidetopfigure}{4}
  \centering
  \includegraphics[width=\textwidth,trim=0 6bp 0 6bp,clip]{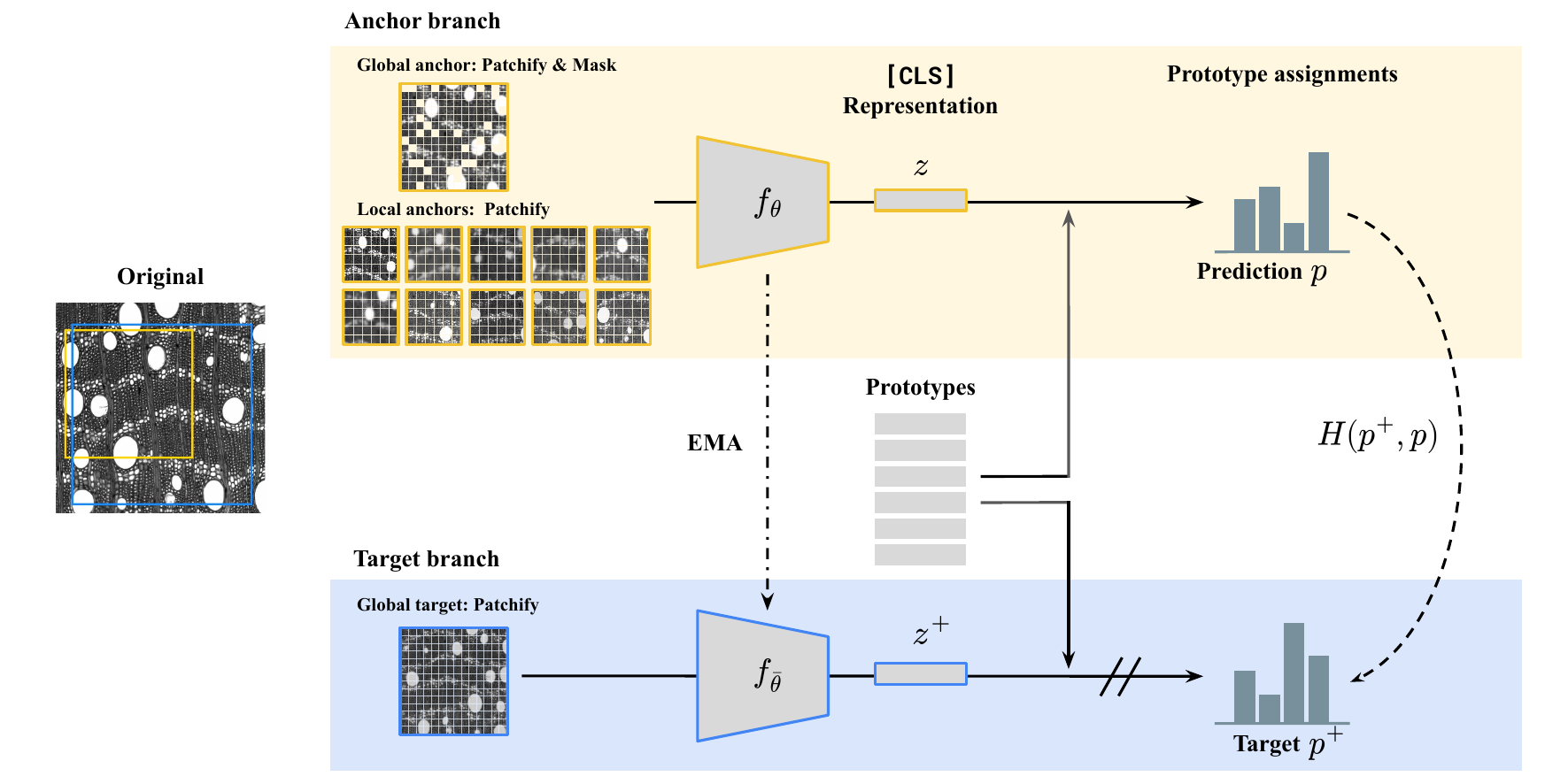}\par
  \caption{MSN pretraining on light micrographs of wood. The student (anchor branch, top) predicts a prototype assignment distribution $p$ from each of its inputs, one masked global crop and ten local crops. The teacher (target branch, bottom) provides the target distribution $p^+$ from a second, unmasked global crop. $H(p^+,p)$ denotes the cross-entropy between the target and predicted distributions. EMA denotes the exponential moving average of the student weights used to update the teacher.}
  \label{fig:wood-msn}
\end{arxivwidetopfigure}

\paragraph{Species identification on held-out trees in XDD.}
We used transverse-section micrographs from 540 trees representing 119 taxa in XDD~\citep{sugiyama2020xdd015}.
We used the taxonomic labels supplied by Kyoto University's Research Institute for Sustainable Humanosphere, treating each named species, subspecies, or variety as a distinct class. We refer to these classes as species-level taxa.
Given micrographs from a small number of reference trees per taxon, we predicted the species-level taxon of each test micrograph from held-out trees of the same taxa.

\paragraph{Cross-magnification specimen retrieval in ArchiWood.}
From the Anatomy collection of ArchiWood~\citep{azizan2017archiwooddata,azizan2017archiwood}, we selected 110 specimens with images at $40\times$, $100\times$, and $200\times$ in each of the transverse, radial, and tangential planes.
For a specimen imaged at one magnification, the task was to retrieve the same specimen among candidates imaged in the same plane at another magnification.

\begin{arxivinlinetable}
  \centering
  \caption{Micrographs retained for pretraining and downstream evaluation.}
  \label{tab:image-counts}
  \begin{NoHyper}
  \small
  \begin{tabular*}{\linewidth}{@{}l@{\extracolsep{\fill}}lr@{}}
    \toprule
    Use & Source & Images \\
    \midrule
    Pretraining & Central African timber~\citep{africa2017data,rosadasilva2017} & 1,219 \\
                & Database of Japanese Woods~\citep{ffprijwdb} & 27,117 \\
                & FSD~1.0 (microscopic)~\citep{martins2013} & 2,230 \\
                & InsideWood~\citep{insidewood,wheeler2011,wheeler2020} & 71,465 \\
    \textbf{Total} & & \textbf{102,031} \\
    \midrule
    Identification & XDD~\citep{sugiyama2020xdd015} & 7,049 \\
    Retrieval & ArchiWood (Anatomy)~\citep{azizan2017archiwooddata} & 1,157 \\
    \bottomrule
  \end{tabular*}
  \end{NoHyper}
\end{arxivinlinetable}

To reduce the influence of color differences due to staining, we converted color micrographs to grayscale.
For rectangular images, we cropped the largest square that fit the image, starting at the upper-left corner.
We resized images as needed and stored them at $600\times600$ pixels. XDD supplied grayscale images at this resolution.

We confirmed through consultation about specimen provenance that XDD and the pretraining corpus shared no individual trees.
We then compared all retained images after preprocessing and found no exact pixel matches within or between the pretraining corpus, XDD, and ArchiWood.
Without records linking specimens across sources, the available images and metadata cannot establish whether another photograph of an ArchiWood specimen was contributed to a pretraining source such as InsideWood.

\subsection{Pretraining via Masked Siamese Networks}
\label{sec:msn-pretraining}

\paragraph{Choice of pretraining method.}
It was unclear how well augmentation recipes developed for natural images would transfer to light micrographs of wood.
To limit our reliance on any particular recipe, we considered mask-based self-supervised learning, in which masking part of the input creates a prediction task.
For example, MAE predicts the pixel values of masked patches from the visible patches and minimizes the mean squared reconstruction error over the masked region~\citep[Sec.~3]{he2022mae}.
In a wood micrograph, surrounding tissue may indicate the typical size and arrangement of cells while leaving the precise positions of individual cell walls and local intensity variations uncertain.
Errors in these details still contribute to the reconstruction loss.
We therefore questioned whether requiring pixel-level reconstruction would encourage the model to learn tissue patterns shared across fields of view.

We considered methods such as data2vec~\citep{baevski2022data2vec} and I-JEPA~\citep{assran2023ijepa} because we thought predicting learned latent representations would better capture tissue structures shared across regions.
Given our corpus of approximately 100,000 micrographs, we selected ViT-S/16 as the backbone.
The original data2vec and I-JEPA studies did not report results for their methods pretrained with this backbone.
MSN combines image augmentation with masking and uses prediction targets in a learned latent space.
The teacher uses the latent representation of an unmasked crop to compute an assignment distribution over shared prototypes, and the student predicts that distribution from other crops of the same image.
\citet[Sec.~5.1, Table~1]{assran2022msn} pretrained ViT-S/16 with MSN and evaluated its frozen features by fitting a linear classifier with one, two, or five labeled images per ImageNet class.
This \emph{Extreme Low-Shot} evaluation speaks to our question of how well pretrained representations can support species identification for wood from other trees when only a few reference trees of known species are available per taxon.
For these reasons, we chose MSN for pretraining on wood micrographs.

\paragraph{Inputs and teacher--student architecture.}
Figure~\ref{fig:wood-msn} shows the crops supplied to the teacher and student.
Both encoders used ViT-S/16, which divides the image into $16\times16$-pixel patches and uses a classification token (CLS) to aggregate information across the image~\citep{dosovitskiy2021vit}.

To preserve cellular detail in the local crops, we sampled them directly from the stored $600\times600$ images.
For example, a square covering 5\% of an image is about 134 pixels on a side at this resolution.
Resizing the full image to $224\times224$ first would leave only about 50 pixels on a side for the same region, requiring upsampling for a $96\times96$ local input.
We used square crops so that resizing them to square inputs would preserve cell aspect ratios.

From each image we sampled two global crops, each covering 30--100\% of the image area, and ten local crops, each covering 5--30\%.
We resized the global and local crops to $224\times224$ and $96\times96$ pixels, respectively.
We adapted the standard MSN augmentation recipe to grayscale micrographs, replicated each augmented crop across three channels, and normalized each channel using its ImageNet mean and standard deviation.
The resulting encoder inputs had shape $3\times224\times224$ for global crops and $3\times96\times96$ for local crops.

\paragraph{Training objective.}
The teacher received one unmasked global crop.
The student received the other global crop with approximately 15\% of its patches removed, along with all ten unmasked local crops.
For each crop, the corresponding encoder projected the CLS token and computed an assignment distribution from the cosine similarities between the projected token and $K=1{,}024$ shared, learnable prototypes.
We sharpened the teacher assignments and balanced them using the Sinkhorn algorithm.

Let $B$ denote the effective batch size in source images per weight update, with $V=11$ student crops per image.
For source image $i$, let $p_i^+$ denote the teacher's assignment distribution and $p_{iv}$ the student's predicted distribution for crop $v$.
For the full batch, the mean student assignment distribution is
\begin{equation}
  \bar p = \frac{1}{BV}\sum_{i=1}^{B}\sum_{v=1}^{V}p_{iv}.
\end{equation}
With $H(q,p)=-\sum_{j=1}^{K}q_j\log p_j$ denoting the cross-entropy in Figure~\ref{fig:wood-msn}, the full-batch MSN objective~\citep{assran2022msn} is
\begin{equation}
    \mathcal{L}_{\mathrm{MSN}}
      = \underbrace{\frac{1}{BV}\sum_{i=1}^{B}\sum_{v=1}^{V}
          H(p_i^+,p_{iv})}_{\mathcal{L}_{\mathrm{CE}}} 
      + \underbrace{\sum_{j=1}^{K}\bar p_j\log(K\bar p_j)}
          _{\mathcal{L}_{\mathrm{me\text{-}max}}}.
  \label{eq:msn-loss}
\end{equation}
The first term averages the cross-entropy over all $BV$ student predictions.
The second term is the mean entropy maximization (me-max) regularizer. We express it as the Kullback--Leibler divergence from $\bar p$ to the uniform distribution over the $K$ prototypes, so it grows as assignments concentrate on fewer prototypes.
We stopped gradients through the teacher targets and updated the teacher weights with an exponential moving average of the student weights.
We used the $\operatorname{log1p}$ formulation of softmax~\citep[Eq.~5]{barron2026softmax} in self-attention and prototype assignment.

\paragraph{Initialization and training settings.}
We trained MSN-W from random initialization.
For MSN-GW, we initialized the backbone from MSN-G, pretrained for 800 epochs on ImageNet-1K, and initialized the projection head, prototypes, and optimizer afresh.
For the main comparison, we trained MSN-W and MSN-GW for 300 epochs each with seeds 0, 1, and 2. In choosing this duration, we considered the computational cost of comparing the two models across seeds and how repeated training on the same wood micrographs might affect generalization.
For runs with the same seed, we matched the image order, augmentations, and patch masks.
To assess transfer performance after longer continued pretraining, we started an independent run from MSN-G with seed 0 and trained for 800 epochs, the duration used for ViT-S/16 in the original MSN study. We refer to this condition as MSN-GW800.

For all pretraining runs on wood micrographs, we used a single NVIDIA GeForce RTX 4070 Ti SUPER GPU with 16~GB of memory.
To fit training into GPU memory while maintaining an effective batch size of $B=1{,}024$, we used microbatches of 64 source images.
Within each microbatch, we computed the teacher targets using the Sinkhorn algorithm and evaluated the me-max term. We used gradient accumulation to average gradients over 16 microbatches per AdamW update.
The learning rate reached 0.001 after a 15-epoch linear warmup and then followed a cosine decay schedule.
For downstream evaluation, we used the teacher encoder from the final epoch of each run.
Table~\ref{tab:app-pretraining-settings} summarizes the settings, Eqs.~\eqref{eq:app-schedule-lr}--\eqref{eq:app-schedule-ema} give the update schedules, and Figure~\ref{fig:app-training-loss} shows both loss terms over training.

\subsection{Encoders and feature extraction}
\label{sec:feature-extraction}

We compared nine conditions at a fixed backbone size (ViT-S/16) to assess pretraining on wood micrographs (Table~\ref{tab:encoders}).
We evaluated one checkpoint for each of the five general-purpose vision foundation models and one for MSN-GW800.
Three checkpoints each for MSN-W, MSN-GW, and the randomly initialized control brought the total to 15 encoders.

\begin{arxivinlinetable}
  \centering
  \caption{Pretraining data for the ViT-S/16 encoders. Arrows indicate continued pretraining on the wood corpus.}
  \label{tab:encoders}
  \begin{NoHyper}
  \small
  \begin{tabular*}{\linewidth}{@{}l@{\extracolsep{\fill}}l@{}}
    \toprule
    Condition & Pretraining data \\
    \midrule
    MoCo~v3 & ImageNet-1K~\citep{chen2021mocov3} \\
    MAE & ImageNet-1K~\citep{he2022mae,xiao2023mae} \\
    iBOT & ImageNet-1K (teacher)~\citep{zhou2022ibot} \\
    MSN-G & ImageNet-1K, 800 epochs~\citep{assran2022msn} \\
    DINOv3 & LVD-1689M (distilled)~\citep{simeoni2026dinov3} \\
    MSN-W & Wood (300 epochs) \\
    MSN-GW & ImageNet-1K $\rightarrow$ wood (300 epochs) \\
    MSN-GW800 & ImageNet-1K $\rightarrow$ wood (800 epochs) \\
    Random & None (initial MSN-W weights) \\
    \bottomrule
  \end{tabular*}
  \end{NoHyper}
\end{arxivinlinetable}

We used publicly released ViT-S/16 checkpoints for the five general-purpose models, including the MAE checkpoint from \citet{xiao2023mae}.
For each seed, we retained the untrained weights from the start of the MSN-W run as a control. We could therefore compare the representation of the same encoder before and after pretraining on wood micrographs.

We also evaluated six publicly released ViT-B/16 and five ViT-L/16 checkpoints on both tasks (Tables~\ref{tab:app-xdd-logistic-main-species} and~\ref{tab:app-archiwood-overall}).
MoCo~v3 contributed a base model, and MAE, iBOT, MSN-G, and DINOv3 contributed both sizes.
At each of the two larger sizes, we evaluated the iBOT ImageNet-1K teacher and ImageNet-22K student as separate conditions.
The larger MAE checkpoints came from \citet{he2022mae}, and the larger MSN-G checkpoints underwent 600 epochs of ImageNet-1K pretraining.
Together, the two comparisons covered 20 conditions and 26 encoders.

For both downstream tasks, we froze every encoder and used the same input at all three sizes. We resized each full grayscale image from $600\times600$ to $224\times224$ pixels by bicubic interpolation, replicated it across three channels, and applied ImageNet channel normalization.
We extracted one single-precision CLS vector per image, with 384, 768, or 1,024 components for ViT-S/16, ViT-B/16, or ViT-L/16, respectively.
For the MSN encoders and their untrained controls, we took the CLS vector immediately before the final layer normalization (LayerNorm), following the public MSN evaluation code. For the four other models, we used the CLS vector returned after this layer by each model's public implementation.
We subtracted each vector's component mean and $\ell_2$-normalized the centered vector.

\section{Experimental Design}
\label{sec:experimental-design}

We used two downstream tasks to characterize the representations learned by self-supervision on light micrographs of wood.
On XDD, we assessed the linear separability of species-level taxa and the consistency of taxon labels in local neighborhoods of the frozen feature space under \emph{Extreme Low-Shot} conditions, splitting the data by individual tree.
On ArchiWood, we assessed the robustness of the representations to changes in magnification through cross-magnification specimen retrieval within each anatomical plane.
For both tasks, we kept all encoders frozen and compared the encoders pretrained on wood micrographs with general-purpose vision foundation models under the same conditions.

\subsection{Extreme Low-Shot species identification}
\label{sec:xdd-low-shot}

We used linear probing as our primary evaluation to assess how readily information distinguishing species-level taxa could be read out from representations learned without using species labels during pretraining.
We considered the setting in which only a few identified reference trees were available per taxon.
Performance in this setting measures how well a linear decision rule fitted to those reference trees generalizes to held-out trees of the same taxa.

We adapted the \emph{Extreme Low-Shot} evaluation of \citet{assran2022msn} to XDD by defining one shot as one labeled transverse-section micrograph from one reference tree.
In the \(s\)-shot setting, each species-level taxon contributed one reference image from each of \(s\) distinct trees.
To evaluate identification on held-out trees of the same taxa, we included only taxa with at least \(s+1\) trees (Table~\ref{tab:xdd-splits}).
The 73 taxa eligible for one-shot evaluation spanned 71 species when subspecies and varieties were grouped by species.

\begin{table}[!htb]
  \centering
  \caption{XDD cohorts and reference sets for the main evaluation. Tree counts include both reference and held-out trees.}
  \label{tab:xdd-splits}
  \begin{tabular*}{\linewidth}{@{}l@{\extracolsep{\fill}}rrr@{}}
    \toprule
    Setting & 1-shot & 2-shot & 5-shot \\
    \midrule
    Minimum trees per taxon & 2 & 3 & 6 \\
    Eligible taxa & 73 & 60 & 33 \\
    Trees in eligible taxa & 494 & 468 & 373 \\
    Reference images per split & 73 & 120 & 165 \\
    \bottomrule
  \end{tabular*}
\end{table}

For each split, we sampled trees uniformly without replacement within each taxon, drawing as many trees as the highest shot count for which that taxon was eligible.
We then sampled one transverse-section micrograph uniformly from each selected tree and randomly ordered the resulting tree--image pairs within each taxon.
The \(s\)-shot reference set used the first \(s\) pairs in this shared ordering for each eligible taxon.
In the main evaluation, the test set contained all images from every tree of each eligible taxon except the \(s\) reference trees used in that setting.
We thus split the data by individual tree and predicted the taxon of each transverse micrograph from a held-out tree.
All encoders, including the larger public models, and both classifiers used the same 30 splits.

Both the eligible taxa and their test images changed with the shot count in the main evaluation.
To assess the effect of adding reference trees, we also compared all three settings on the same 33 taxa. Within each split, we excluded the five-shot reference trees of each taxon from testing at all three shot counts, keeping the test images fixed.
Table~\ref{tab:app-xdd-logistic-fixed-species} gives the linear-probe results for these 33 taxa.

To assess whether images from different trees of the same taxon were close in feature space, we also used a weighted \(k\)-nearest neighbor classifier.
For each test image, we selected the \(s\) reference images with the highest cosine similarities. Each selected image contributed a vote for its taxon with weight proportional to \(\exp(c/\tau)\), where \(c\) is its cosine similarity to the test image and \(\tau=0.07\) is the temperature.
At one shot, the predicted taxon was therefore the label of the single nearest reference image.
Tables~\ref{tab:app-xdd-knn-main-species}--\ref{tab:app-xdd-knn-main-family} report the main evaluation, and Tables~\ref{tab:app-xdd-knn-fixed-species}--\ref{tab:app-xdd-knn-fixed-family} report the comparison on the same 33 taxa.

\subsection{Linear probing and balanced accuracy}
\label{sec:xdd-metrics}

For each encoder, split, and shot count, we kept the encoder frozen and fitted only the weights of a multinomial logistic regression classifier to features from the labeled reference images.
We used no intercept and set the \(\ell_2\) regularization coefficient to \(0.0025/N\), where \(N\) is the number of reference images in the split.

Although each taxon contributed the same number of reference images in XDD, variation across taxa in the number of test trees and images per tree produced class imbalance in the test set.
For example, in the first split of the main one-shot evaluation, each of the 73 taxa contributed one reference image, but the number of test images per taxon ranged from 8 to 258.
If accuracy were computed over all test images pooled together, the most represented taxon would carry about 32 times the weight of the least represented taxon.
A classifier could therefore score well overall by correctly identifying taxa with many test images even if it frequently misidentified taxa with few images.

We used Top-1 Balanced Accuracy to assess how often the classifier ranked the correct species-level taxon first.
To reflect how an examiner might check the candidates in rank order against reference specimens, we used Top-5 Balanced Accuracy to assess how often the correct taxon appeared among the top five candidates.
For each split and each true taxon, we calculated the fraction of test images for which that taxon ranked first and the fraction for which it appeared among the five highest-scoring distinct taxa.
For each metric, we then averaged the corresponding fractions with equal weight across taxa.

For the \(s\)-shot condition of a given split, let \(\mathcal{C}_s\) be the set of eligible species-level taxa, \(\mathcal{T}_{s,c}\) the set of test images whose true taxon is \(c\), and \(\mathcal{P}_{s,k}(x)\) the set of \(k\) distinct taxa with the highest scores for image \(x\).
We computed Top-\(k\) Balanced Accuracy as
\begin{equation}
  \mathrm{B.\,Acc.}^{(s)}_k =
  \frac{1}{|\mathcal{C}_s|}\sum_{c\in\mathcal{C}_s}
  \frac{1}{|\mathcal{T}_{s,c}|}\sum_{x\in \mathcal{T}_{s,c}}
  \mathbf{1}\!\left\{c\in \mathcal{P}_{s,k}(x)\right\},
  \label{eq:xdd-balanced-accuracy}
\end{equation}
where \(\mathbf{1}\{\cdot\}\) denotes the indicator function, \(s\in\{1,2,5\}\) the number of reference trees per taxon, and \(k\in\{1,5\}\) the number of ranked predictions used for scoring.
Appendix~\ref{app:xdd} defines the scores at each taxonomic rank, including hits among the five highest-scoring taxa for logistic regression (Eq.~\ref{eq:app-taxa-top5}) and the five nearest reference images for weighted \(k\)-nearest neighbors (Eq.~\ref{eq:app-images-hit5}).

For Random, MSN-W, and MSN-GW, we computed each metric separately for seeds 0, 1, and 2 and averaged the three values within each split.
For the other conditions, we used the single checkpoint's score for each split.
For every condition, we report the mean and sample standard deviation across the 30 splits.

\subsection{Cross-magnification specimen retrieval}
\label{sec:archiwood-retrieval}

Increasing the magnification narrows the field of view and enlarges individual structures, even within the same anatomical plane of the same wood specimen.
We tested whether a frozen encoder could still rank the matching specimen above other specimens across this change.
For example, for a transverse-plane query at \(40\times\), we ranked 110 candidate specimens represented by transverse micrographs at \(100\times\).
The single correct match was the specimen with the same CTFT accession number as the query.

\begin{figure}[!htb]
  \centering
  \includegraphics[width=\linewidth,trim=0 14bp 0 11bp,clip]{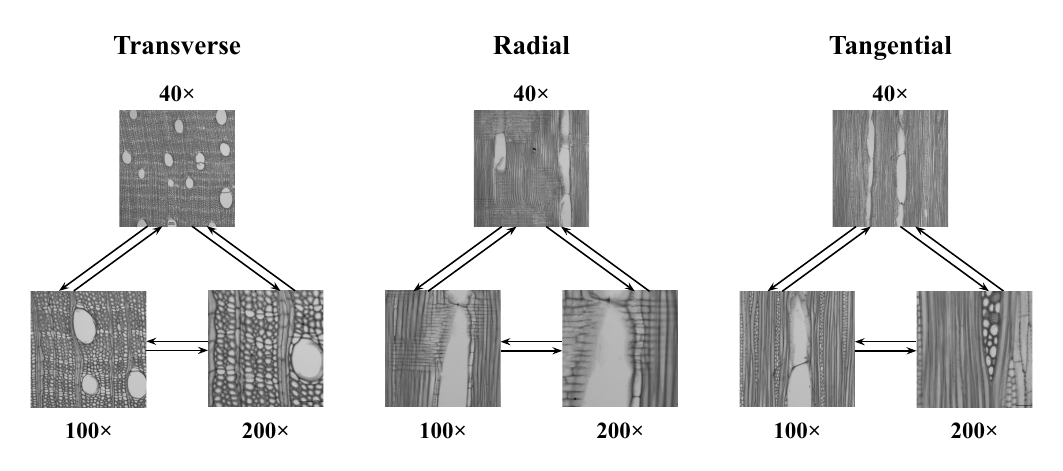}\par
  \caption{Cross-magnification specimen retrieval within the transverse, radial, and tangential planes (left to right). In each plane, the top, lower-left, and lower-right images show \(40\times\), \(100\times\), and \(200\times\), respectively. Each arrow points from the query magnification to the reference magnification.}
  \label{fig:archiwood-retrieval}
\end{figure}

We took the magnifications from the distributed image filenames.
The methods description on the Zenodo release page lists \(40\times\), \(200\times\), and \(400\times\)~\citep{azizan2017archiwooddata}.
The filenames record \(40\times\), \(100\times\), and \(200\times\), consistent with the imaging conditions reported by \citet[Section~2.1 and Figure~1]{azizan2017archiwood}.
We evaluated all three magnification pairs in both directions within each of the transverse, radial, and tangential planes (Figure~\ref{fig:archiwood-retrieval}).
All methods used the same 110 specimens, each serving once as a query in each direction, giving 1,980 queries across 18 directions.

\paragraph{Retrieval with frozen encoders.}
For each combination of CTFT accession number, anatomical plane, and magnification, we averaged the normalized feature vectors from all available fields of view and \(\ell_2\)-normalized the mean.
This yielded one vector per specimen at each plane and magnification, regardless of the number of fields of view.
We ranked the 110 candidate specimens by the cosine similarity between the query vector and each candidate's vector at the other magnification.
We used this retrieval accuracy to assess how well the learned whole-image representations retained information that distinguished specimens across magnifications.

\paragraph{Local feature matching as a reference.}
The Scale-Invariant Feature Transform (SIFT) is an established method for matching local structures across changes in image scale and rotation~\citep{lowe2004sift}.
It detects repeatable keypoints across scales and describes each keypoint's neighborhood relative to its scale and dominant orientation.
These properties make SIFT well suited to matching tissue structures visible in both fields of view at different magnifications.
We combined SIFT with geometric verification by random sample consensus (RANSAC)~\citep{fischler1981ransac}. The retrieval accuracy obtained by this direct, scale-aware local matching procedure served as a reference for interpreting the frozen encoders' performance.

We extracted SIFT keypoints from the same \(224\times224\)-pixel images used for the encoders and matched descriptors for each pair of images at different magnifications.
We retained mutual nearest neighbors that passed Lowe's ratio test in both directions (nearest descriptor distance less than 0.8 times the second-nearest distance).
We removed matches at duplicate coordinates. Image pairs with fewer than two correspondences scored zero. Two correspondences determine a similarity transform, so pairs with exactly two scored two directly.
With three or more, we estimated the transform (scaling, rotation, and translation) from lower to higher magnification by RANSAC and counted correspondences with position errors of at most three pixels in the higher-magnification image.
For each query, we ranked the 110 candidate specimens by the mean of this score across all pairs of query and candidate fields of view.

Top-1 Accuracy and Top-5 Accuracy measured the fraction of queries for which the correct specimen ranked first or within the top five, respectively.
When a tie spanned the top-\(k\) cutoff, a correct match in the tied group received fractional credit equal to its probability of inclusion under uniform random tie-breaking.
The expected accuracies under random ranking were \(1/110\) (0.91\%) and \(5/110\) (4.55\%), respectively.
We weighted the six directions equally within each plane and all 18 directions equally for the overall score.
For conditions with three seeds, we first computed these scores for each checkpoint and then reported their mean and sample standard deviation across seeds.

\subsection{Visualizing image and patch representations}
\label{sec:representation-visualization}

We compared MSN-G with the 300-epoch MSN-W and MSN-GW checkpoints trained with seed~0.
From the pretraining corpus, we selected the 81,692 micrographs whose anatomical plane was recorded as transverse, radial, or tangential.
We extracted CLS features from the same images with each encoder and fitted Uniform Manifold Approximation and Projection (UMAP)~\citep{mcinnes2018umap} independently to each feature set to obtain two-dimensional embeddings.
We used cosine distance, 15 neighbors, a minimum distance of 0.1, and random seed~0.
In Figure~\ref{fig:wood-umap}a, points are colored by anatomical plane.
Figure~\ref{fig:wood-umap}b enlarges the boxed region of transverse micrographs in each encoder's embedding.
We selected the 30 families with the most images across all transverse micrographs and colored points from those families within each box by family.

Following Figure~3 of \citet{simeoni2026dinov3}, we visualized each reference patch's cosine similarity to all patches in the same micrograph (Figure~\ref{fig:patch-similarity}).
We selected one micrograph per anatomical plane from the downstream datasets.
To preserve spatial resolution, we cropped the central \(592\times592\) pixels from each \(600\times600\) image and divided the crop into a \(37\times37\) grid of \(16\times16\)-pixel patches.
We used bicubic interpolation to resize the patch position embeddings from their original \(14\times14\) grid to this \(37\times37\) grid.
We chose three reference positions per image and used the same positions for all three encoders.
We extracted the patch tokens from the final Transformer block before the final LayerNorm, \(\ell_2\)-normalized each token, and took the dot product of each reference vector with every patch vector.
We displayed each cosine similarity at its patch's position in the grid.

\section{Results}
\label{sec:results}

\subsection{Quantitative results on downstream tasks}
\label{sec:downstream-results}

We pretrained ViT-S/16 by self-supervision on light micrographs of wood. For the primary comparisons in Tables~\ref{tab:xdd-results} and~\ref{tab:archiwood-results}, we therefore used general-purpose encoders with the same ViT-S/16 backbone to compare frozen features across pretraining datasets and methods at a fixed model size.
The supplementary comparisons included general-purpose ViT-B/16 and ViT-L/16 encoders to assess how the smaller wood-pretrained models performed against larger models.

\paragraph{Species identification with few reference trees on XDD.}
In the primary one-shot evaluation, we used one transverse micrograph from one reference tree per taxon. A linear classifier trained on frozen MSN-GW features placed the correct taxon among its five highest-ranked predictions for micrographs from held-out trees of the same taxa, with a Top-5 Balanced Accuracy of 84.88\% across 73 species-level taxa.
With the same ViT-S/16 backbone, MSN-G, the starting point for continued pretraining, achieved 73.97\%, and iBOT, the best general-purpose encoder on this metric, achieved 75.49\%.
MSN-GW also had the highest one-shot Top-1 Balanced Accuracy (42.26\%). Among the ViT-S/16 encoders, MSN-GW led on both metrics at two shots. At five shots, iBOT ranked first on Top-1 and MSN-GW on Top-5 (Table~\ref{tab:xdd-results}).

\begin{table*}[!tp]
  \centering
  \caption{XDD identification on held-out trees of the same taxa using a linear probe on frozen ViT-S/16 features. Each shot adds one transverse micrograph per taxon from a distinct reference tree (73 taxa spanning 71 species at one shot). Top-1 and Top-5 Balanced Accuracy are means (\%) \(\pm\) sample SD (percentage points) over 30 splits. For Random, MSN-W, and MSN-GW, we averaged scores across three seeds within each split. Column maxima are bold and shaded blue.}
  \label{tab:xdd-results}
  \small
  \begin{resulttabular}{6}
    \toprule
    & \multicolumn{2}{c}{1-shot (73 taxa)} & \multicolumn{2}{c}{2-shot (60 taxa)} & \multicolumn{2}{c}{5-shot (33 taxa)} \\
    \cmidrule(lr){2-3}\cmidrule(lr){4-5}\cmidrule(l){6-7}
    Condition & Top-1 & Top-5 & Top-1 & Top-5 & Top-1 & Top-5 \\
    \midrule
    MoCo~v3 & $38.15 \pm 2.01$ & $73.76 \pm 1.93$ & $50.56 \pm 1.99$ & $86.71 \pm 1.52$ & $62.94 \pm 2.47$ & $96.04 \pm 0.98$ \\
    MAE & $29.26 \pm 1.71$ & $64.80 \pm 2.11$ & $41.96 \pm 2.34$ & $80.66 \pm 1.41$ & $53.76 \pm 2.25$ & $92.80 \pm 1.40$ \\
    iBOT & $38.98 \pm 2.16$ & $75.49 \pm 1.95$ & $52.66 \pm 2.14$ & $88.49 \pm 1.59$ & \bestresult{64.93}{2.07} & $96.49 \pm 1.13$ \\
    MSN-G & $38.43 \pm 2.35$ & $73.97 \pm 1.80$ & $51.87 \pm 1.95$ & $86.90 \pm 1.52$ & $62.65 \pm 2.25$ & $95.77 \pm 1.14$ \\
    DINOv3 & $36.70 \pm 1.99$ & $71.99 \pm 2.07$ & $49.78 \pm 2.77$ & $86.07 \pm 1.51$ & $63.00 \pm 2.64$ & $95.02 \pm 1.06$ \\
    \midrule
    MSN-W & $40.41 \pm 1.44$ & $78.51 \pm 1.59$ & $50.59 \pm 2.34$ & $88.20 \pm 1.63$ & $61.87 \pm 2.35$ & $96.09 \pm 0.97$ \\
    MSN-GW & \bestresult{42.26}{2.58} & \bestresult{84.88}{1.55} & \bestresult{53.16}{2.17} & \bestresult{93.41}{0.98} & $63.30 \pm 1.86$ & \bestresult{97.63}{0.77} \\
    MSN-GW800 & $38.16 \pm 2.16$ & $79.90 \pm 2.13$ & $50.23 \pm 2.23$ & $89.20 \pm 1.94$ & $62.22 \pm 2.43$ & $97.02 \pm 0.98$ \\
    \midrule
    Random & $5.76 \pm 0.52$ & $20.07 \pm 1.24$ & $8.79 \pm 0.62$ & $28.31 \pm 1.42$ & $14.80 \pm 1.20$ & $45.39 \pm 1.43$ \\
    \bottomrule
  \end{resulttabular}
\end{table*}

To assess the effect of the number of reference trees, we held the 33 taxa and the test images fixed across shot counts within each split.
MSN-GW achieved higher Top-5 Balanced Accuracy than every general-purpose encoder across all three backbone sizes at each shot count.
Its lead over the best general-purpose encoder at each shot count narrowed from 6.9 percentage points at one shot to 3.7 at two shots and 1.0 at five shots (Table~\ref{tab:app-xdd-logistic-fixed-species}).
Nearest-neighbor retrieval with frozen features showed the same one-shot advantage on these 33 taxa. Using each test image from a held-out tree as the query, we ranked the reference images by cosine similarity. Species-level Balanced Hit@5 (top five reference images) was 90.69\% for MSN-GW and 84.32\% for iBOT, the highest-scoring general-purpose encoder (Table~\ref{tab:app-xdd-knn-fixed-species}).

When we included larger models in the primary one-shot evaluation across 73 taxa, MSN-G (ViT-L/16) led the general-purpose encoders on both Top-1 (39.92\%) and Top-5 Balanced Accuracy (77.14\%).
With just one reference tree per taxon, continued self-supervised pretraining on wood micrographs allowed the smaller ViT-S/16 to outperform every general-purpose ViT-B/16 and ViT-L/16 evaluated on both metrics. It retained this advantage in placing the correct taxon among the top five predictions in the primary two- and five-shot evaluations (Table~\ref{tab:app-xdd-logistic-main-species}).

\paragraph{Robustness to changes in imaging magnification on ArchiWood.}
Contrastive learning and self-distillation are among the self-supervised approaches that train on views cropped from different locations and at different scales within the same image~\citep{chen2020simclr,zhou2022ibot}. Learning to match information across these crops may give the representations some degree of scale invariance.

We used cross-magnification specimen retrieval within the same anatomical plane to assess how well features learned from natural images retained specimen identity when the microscope magnification changed, and how much self-supervised pretraining on wood micrographs improved this robustness.
With ViT-S/16 backbones, the five general-purpose vision foundation models achieved 30.96--32.47\% Top-5 Accuracy in ranking the 110 candidate specimens.
Within the MSN family, ImageNet-pretrained MSN-G achieved 32.47\%, MSN-GW reached 50.49\% after continued pretraining on wood micrographs, and MSN-W, pretrained from scratch on wood micrographs, reached 54.95\% (Table~\ref{tab:archiwood-results}).

\begin{table}[!t]
  \centering
  \caption{Cross-magnification specimen retrieval on ArchiWood with frozen ViT-S/16 features and the SIFT + RANSAC reference. Top-1 and Top-5 Accuracy (\%) among 110 candidate specimens are averaged equally over 18 directions. For conditions with three seeds, we report the mean \(\pm\) sample SD across seeds. Column maxima are bold and shaded blue.}
  \label{tab:archiwood-results}
  \small
  \begin{resulttabular}{2}
    \toprule
    Method & Top-1 & Top-5 \\
    \midrule
    MoCo~v3 & $13.23$ & $32.37$ \\
    MAE & $12.83$ & $30.96$ \\
    iBOT & $13.64$ & $31.21$ \\
    MSN-G & $14.04$ & $32.47$ \\
    DINOv3 & $13.33$ & $31.21$ \\
    \midrule
    MSN-W & $30.54 \pm 0.81$ & \bestresult{54.95}{1.36} \\
    MSN-GW & $28.11 \pm 2.32$ & $50.49 \pm 2.09$ \\
    MSN-GW800 & $21.62$ & $40.10$ \\
    \midrule
    Random & $5.94 \pm 0.41$ & $20.67 \pm 0.56$ \\
    \midrule
    SIFT + RANSAC & \bestresult{39.22}{} & $43.54$ \\
    \bottomrule
  \end{resulttabular}
\end{table}

\begin{arxivfittedtopfigure}{10}{umap_G_W_GW.pdf}
  \caption{UMAP projections of frozen features from the same pretraining micrographs for MSN-G, MSN-W, and MSN-GW. (a) Each point represents one micrograph, colored by anatomical plane. (b) Each panel enlarges the boxed region and shows transverse micrographs from the 30 families with the most transverse micrographs in the full dataset, colored by family.}
  \label{fig:wood-umap}
\end{arxivfittedtopfigure}

\begin{arxivwidetopfigure}{11}
  \centering
  \includegraphics[width=\textwidth]{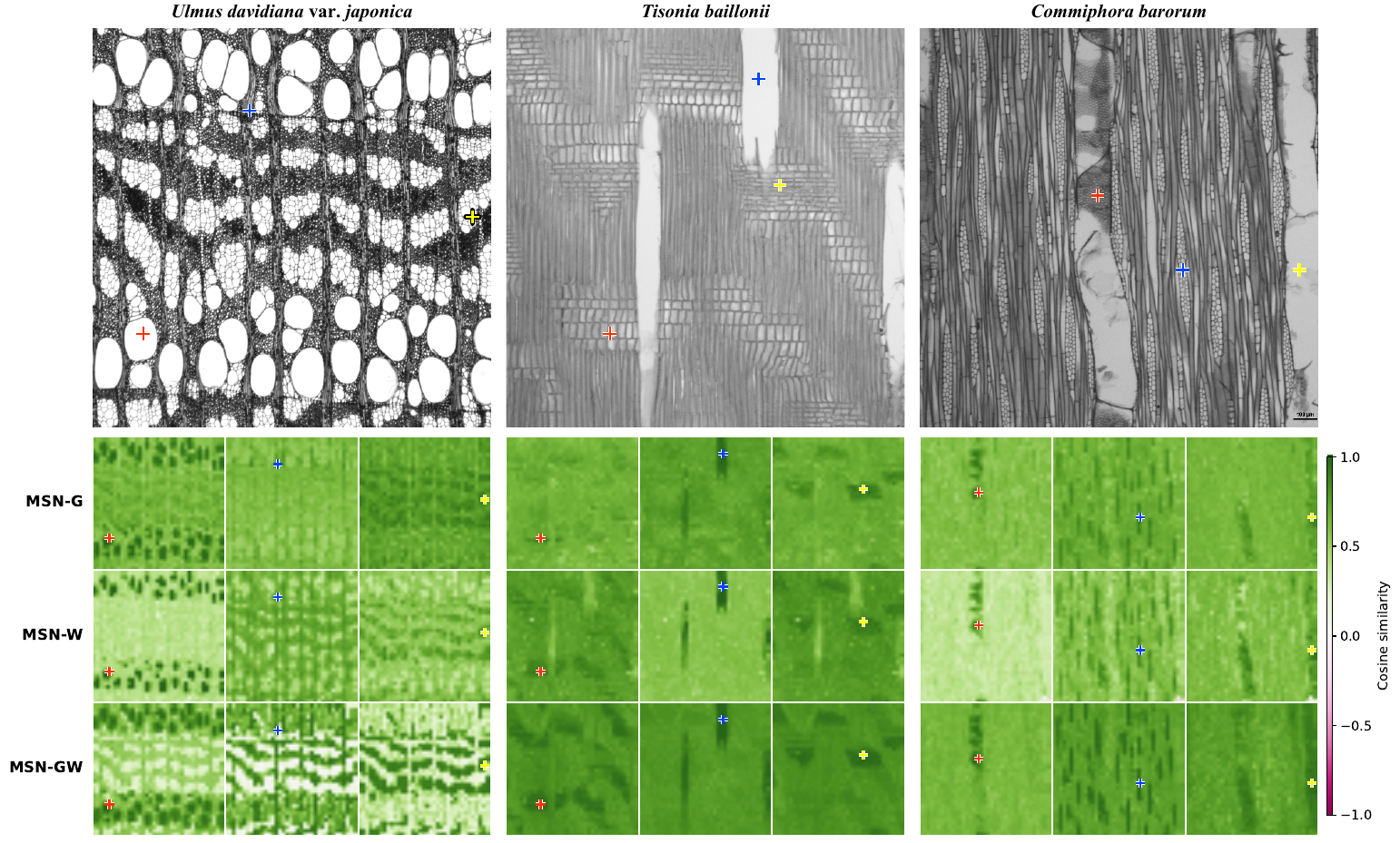}\par
  \caption{Within-image patch similarity in transverse, radial, and tangential micrographs (left to right). Colored crosses mark the three reference patches in each micrograph. The maps show cosine similarity between each reference patch and every patch in the same micrograph, with a separate row for each encoder.}
  \label{fig:patch-similarity}
  \par\vspace*{\baselineskip}
\end{arxivwidetopfigure}

Even with ViT-B/16 and ViT-L/16 included, the highest Top-5 Accuracy among general-purpose encoders was 34.44\%. Robustness to scale changes learned from crops of natural images did not transfer well to cross-magnification specimen retrieval. With self-supervised pretraining on wood micrographs, the smaller ViT-S/16 retrieved the same specimen across magnifications more accurately than any of the larger general-purpose encoders evaluated (Table~\ref{tab:app-archiwood-overall}).

SIFT + RANSAC matches local features across scales and verifies their geometric consistency. Its Top-1 Accuracy was 39.22\%, compared with 30.54\% for MSN-W, the best-performing encoder.
On Top-5 Accuracy, MSN-W achieved 54.95\% and SIFT + RANSAC 43.54\%. For shortlisting specimens across magnifications, MSN-W's frozen whole-image features thus provided robustness comparable to scale-aware local feature matching (Table~\ref{tab:archiwood-results}).

For the ViT-S/16 versions of MSN-W and MSN-G, respectively, Top-5 Accuracy was 63.43\% and 27.88\% in the transverse plane, 61.97\% and 31.21\% in the tangential plane, and 39.44\% and 38.33\% in the radial plane.
MSN-W exceeded MSN-G by 35.55 percentage points in the transverse plane and 30.76 in the tangential plane. The gap narrowed to 1.11 points in the radial plane.

SIFT + RANSAC achieved Top-5 Accuracy of 52.02\% in the transverse plane, 36.45\% in the tangential plane, and 42.15\% in the radial plane. MSN-W exceeded this local matching reference in the transverse and tangential planes, while SIFT + RANSAC scored higher in the radial plane (Table~\ref{tab:app-archiwood-planes}).
The ranking of the two wood-pretrained encoders also varied by task. MSN-GW outperformed MSN-W at every shot count on XDD, whereas MSN-W outperformed MSN-GW on both Top-1 and Top-5 Accuracy averaged across the 18 retrieval directions on ArchiWood.

\subsection{Qualitative evaluation}
\label{sec:qualitative-results}

\paragraph{Grouping by anatomical plane and family in whole-image features.}
In the UMAP projections of frozen features from the 81,692 pretraining micrographs with a recorded anatomical plane, transverse, radial, and tangential micrographs generally grouped by plane for all three encoders (Figure~\ref{fig:wood-umap}a).
In the enlarged transverse regions, images from the same family sometimes clustered locally with MSN-W and MSN-GW. This pattern was less apparent with MSN-G (Figure~\ref{fig:wood-umap}b).

\paragraph{Patch features and tissue structure within images.}
We selected one micrograph per plane and used the same reference patch locations for all three encoders. With MSN-W and MSN-GW, regions elsewhere in the field of view that showed tissue structures resembling those in the reference patch tended to have high cosine similarity to it. The correspondence between high-similarity regions and tissue structure was less distinct with MSN-G (Figure~\ref{fig:patch-similarity}).
These qualitative observations suggest that patch features from MSN-W and MSN-GW could support supervised semantic segmentation to assign a tissue type to each pixel and object detection to locate anatomical features such as vessels and rays.

\newpage
\section{Discussion}
\label{sec:discussion}

\begin{arxivrighttoptable}{11}
  \centering
  \caption{Nearest-neighbor genus and family match rates in the main one-shot XDD evaluation, averaged equally over 15 eligible genera and seven eligible families, respectively. Scores were aggregated across splits and seeds as in Table~\ref{tab:app-xdd-knn-main-species}.}
  \label{tab:xdd-neighbor-exclusions}
  \small
  \setlength{\tabcolsep}{2pt}
  \begin{tabular*}{\linewidth}{@{\extracolsep{\fill}}llrr@{}}
    \toprule
    Excluded & Nearest neighbor & MSN-G & MSN-GW \\
    \midrule
    Same species & Same genus, other species & 40.56\% & 50.03\% \\
    Same genus   & Same family, other genus & 43.90\% & 55.34\% \\
    \bottomrule
  \end{tabular*}
\end{arxivrighttoptable}

\paragraph{Number of reference trees and taxonomic grouping in feature space.}
When we held the 33 XDD taxa and test images fixed for linear probing, MSN-GW's lead over MSN-G in Top-5 Balanced Accuracy narrowed from 9.84 percentage points at one shot to 5.45 at two shots and 1.86 at five shots (Table~\ref{tab:app-xdd-logistic-fixed-species}).
With only one reference tree per taxon, the representation must capture differences among taxa that persist across individual trees.
With more reference trees, a linear classifier can use multiple examples of within-taxon variation even with MSN-G features, which may help explain why the performance gap narrowed.
The narrowing gap may also partly reflect a ceiling effect, as Top-5 Balanced Accuracy approached 100\% for both models as the number of reference trees increased.
In the main one-shot evaluation across 73 taxa, we compared each test image with all 73 reference images. Species-level Balanced Hit@5 (top five reference images), which measures how often the correct taxon appeared among the five references with the highest cosine similarity, rose from 72.32\% for MSN-G to 82.17\% for MSN-GW (Table~\ref{tab:app-xdd-knn-main-species}).
When we excluded the test tree's species, including its subspecies and varieties, the nearest neighbor more often belonged to another species of the same genus with MSN-GW than with MSN-G. When we excluded the entire genus, the nearest neighbor more often belonged to another genus of the same family with MSN-GW (Table~\ref{tab:xdd-neighbor-exclusions}).
These results suggest that continued pretraining on wood micrographs yielded a feature space in which neighborhoods of transverse micrographs better reflected the taxonomic hierarchy of species, genera, and families. We obtained these representations without using species labels during pretraining.
The family-level result is consistent with the observation in Figure~\ref{fig:wood-umap}b that transverse micrographs from the same family showed stronger local clustering with MSN-GW than with MSN-G.

\paragraph{Scale invariance of features used for cross-magnification specimen retrieval.} During pretraining, MSN-W matched large and small crops from the same light micrograph of wood and learned features shared across fields of view of different sizes. Based on the nominal magnifications in ArchiWood, we estimate that the higher-magnification field of view covers 16\% of the area of the lower-magnification field for the \(40\times\) and \(100\times\) pair and 25\% for the \(100\times\) and \(200\times\) pair. Both estimates fall within the range of local crop areas used during pretraining (5--30\% of the original image area). For \(40\times\) and \(200\times\), the estimated area ratio of 4\% falls below this range. For this pair, MSN-W's Top-1 Accuracy and Top-5 Accuracy were lower than for the other two pairs in both retrieval directions in the transverse, radial, and tangential planes (Tables~\ref{tab:app-archiwood-transverse-top1}--\ref{tab:app-archiwood-tangential-top5}). Of the two pairs within the local crop range, the one with the smaller magnification ratio did not consistently yield higher accuracy. With \(100\times\) queries, changing the candidate magnification from \(40\times\) to \(200\times\) left MSN-W's Top-5 Accuracy nearly unchanged in the transverse plane (76.67\% and 75.76\%, respectively). Accuracy fell from 83.64\% to 57.58\% in the tangential plane and rose from 46.67\% to 56.36\% in the radial plane. When we reversed the search direction and held the candidates at \(100\times\), accuracy was again higher with \(40\times\) queries in the tangential plane and \(200\times\) queries in the radial plane (Tables~\ref{tab:app-archiwood-transverse-top5}, \ref{tab:app-archiwood-radial-top5}, and~\ref{tab:app-archiwood-tangential-top5}). These results suggest that the scale invariance of the features MSN-W uses to distinguish specimens depends on the anatomical plane. The arrangement of anatomical features across a wide field of view in the tangential plane and local structures visible in a narrower field of view in the radial plane may have helped identify the same specimen across magnifications. The relative proportions of the anatomical planes in the pretraining images may also have contributed to these differences in retrieval accuracy. Of the 81,692 pretraining micrographs whose metadata identified one of the three planes, 46.6\% were transverse, 29.9\% tangential, and 23.5\% radial. More frequent opportunities during pretraining to match anatomical features in transverse micrographs across crops of different sizes may help explain why \(100\times\) transverse queries retrieved the same specimen with similar accuracy at \(40\times\) and \(200\times\).

\paragraph{Effect of initialization from natural-image pretraining on downstream tasks.} Which encoder performed better, MSN-W or MSN-GW, depended on the downstream task. We compared the two encoders on transverse micrographs using the cosine similarity of their frozen features. In the one-shot XDD evaluation across 73 species-level taxa, species-level Balanced Hit@5 (top five reference images) was 75.60\% for MSN-W and 82.17\% for MSN-GW (Table~\ref{tab:app-xdd-knn-main-species}). In cross-magnification specimen retrieval on ArchiWood, Top-5 Accuracy averaged over the six transverse-plane directions was 63.43\% for MSN-W and 56.06\% for MSN-GW (Table~\ref{tab:app-archiwood-planes}). Although both models trained on the same wood micrographs, the two loss terms in Equation~\eqref{eq:msn-loss} followed different trajectories for MSN-W, which started from random initialization, and MSN-GW, which started from MSN-G pretrained on ImageNet (Figure~\ref{fig:app-training-loss}). At epoch 300, \(\mathcal{L}_{\mathrm{CE}}\) averaged 3.61 for MSN-W and 3.43 for MSN-GW across three seeds. Although MSN-GW had lower cross-entropy, it did not outperform MSN-W in cross-magnification specimen retrieval. Both values of \(\mathcal{L}_{\mathrm{me\text{-}max}}\) were small (0.0315 and 0.0416, respectively). For both encoders, the entropy of the student's mean assignment distribution within a microbatch was thus close to that of a uniform distribution. Imbalance in prototype assignments alone is therefore unlikely to explain why the model ranking reversed across tasks. This reversal may reflect a trade-off between invariance to variation among individual trees of the same taxon and retention of local differences in wood anatomy that help distinguish specimens. Through pretraining on natural images, MSN-G acquired the ability to extract features shared by objects in the same semantic category. In the original study, these features supported classification of ImageNet objects using only a few labeled images per category \citep[Table~1]{assran2022msn}. Inheriting this ability may have helped MSN-GW capture taxon-specific features that are robust to variation among individual trees during continued pretraining on wood micrographs. MSN-W inherited no bias from pretraining on natural images and learned its representation from scratch by matching large and small crops of the same wood micrograph. This may have helped MSN-W retain local features, such as the distribution of vessels and the spacing of rays, that distinguish specimens across magnifications. SIFT + RANSAC, which matches local keypoints across magnifications and verifies their spatial relationships, achieved a mean Top-1 Accuracy of 48.27\% across the six transverse-plane directions, compared with 37.98\% for MSN-W (Table~\ref{tab:app-archiwood-planes}). This result also shows that local feature correspondences are useful for identifying the same specimen across magnifications.

\paragraph{Specialization for natural images and transfer to wood micrographs.} In the original DINOv3 study, the ViT-S/16, ViT-B/16, and ViT-L/16 models were distilled from the same teacher pretrained on approximately 1.7 billion natural images, and ImageNet-ReaL classification performance improved with each increase in model size \citep[Table~14]{simeoni2026dinov3}. In the one-shot XDD evaluation across 73 species-level taxa, both species-level Top-5 Balanced Accuracy with linear probing and species-level Balanced Hit@5 (top five reference images) with weighted \(k\)-nearest neighbors declined with each increase in model size (Tables~\ref{tab:app-xdd-logistic-main-species} and~\ref{tab:app-xdd-knn-main-species}). In cross-magnification specimen retrieval on ArchiWood, mean Top-5 Accuracy across the 18 directions was highest for ViT-B/16 and lowest for ViT-L/16 (Table~\ref{tab:app-archiwood-overall}). For iBOT, we compared the ImageNet-1K teacher and ImageNet-22K student checkpoints released by the authors at each of two model sizes \citep{zhou2022ibot}. ImageNet-22K covers a wider range of objects, with approximately 22,000 categories compared with 1,000 in ImageNet-1K. At both ViT-B/16 and ViT-L/16, the ImageNet-22K student scored below the ImageNet-1K teacher on all three metrics (Tables~\ref{tab:app-xdd-logistic-main-species}, \ref{tab:app-xdd-knn-main-species}, and~\ref{tab:app-archiwood-overall}). One hypothesis is that, among models pretrained on large natural-image corpora, those with greater capacity encode high-level semantic information such as object categories and scene context more strongly in the CLS representation of the whole image. In light micrographs of wood, low- to mid-level visual features such as cell wall outlines and the arrangement of vessels and ray parenchyma cells may be important cues for distinguishing species and specimens. Specialization for the semantic content of natural images may have widened the domain gap in transfer to wood micrographs. Across the two downstream tasks we evaluated, choosing publicly available weights from a larger model or one pretrained on a larger corpus did not necessarily improve transfer to wood micrographs.

\paragraph{Decline in transfer performance with prolonged continued pretraining.}
For the main comparison, we chose 300 epochs given the computational cost of training both MSN-W and MSN-GW with three seeds each.
For MSN-GW, we added an 800-epoch run with seed~0 because we expected that extending continued pretraining on wood micrographs to the 800 epochs used for ViT-S/16 in the original MSN study would further improve transfer performance.
We compared the final encoders from the 300- and 800-epoch runs, both started independently from the same MSN-G checkpoint with seed~0. Contrary to our expectation, Top-5 Balanced Accuracy fell from 85.20\% to 79.90\% in the one-shot XDD evaluation across 73 taxa, and mean Top-5 Accuracy across the 18 directions of cross-magnification specimen retrieval on ArchiWood fell from 51.82\% to 40.10\%.
In the final epoch of each run, \(\mathcal{L}_{\mathrm{CE}}\) was lower for the 800-epoch run (3.23) than for the 300-epoch run (3.43) (Figure~\ref{fig:app-training-loss}).
By contrast, \(\mathcal{L}_{\mathrm{me\text{-}max}}\) was slightly higher for the 800-epoch run (0.0449) than for the 300-epoch run (0.0419). Even so, in both runs the entropy of the student's mean assignment distribution within a microbatch was close to that of a uniform distribution. Imbalance in prototype assignments alone is therefore unlikely to explain the decline in performance on both downstream tasks.
\citet[Sec.~4.1, Figs.~5--6]{simeoni2026dinov3} reported that during prolonged DINOv3 training, image classification accuracy continued to improve even as regions unrelated to a reference patch showed high similarity to it and the patch representations used for segmentation deteriorated.
One interpretation of our results is that as the encoder memorized patterns specific to individual training images, anatomical features that support generalization across individual trees or magnifications contributed less to the CLS representation. The resulting degradation of the CLS representation could explain the decline in performance on both downstream tasks.
However, the learning rate, weight decay, and teacher exponential moving average coefficient followed different schedules for the two training durations (Appendix~B, Eqs.~\eqref{eq:app-schedule-lr}--\eqref{eq:app-schedule-ema}), so we cannot attribute the decline solely to the number of epochs.
The lesson is that a training duration that worked in the original study of a self-supervised method can yield poorer transfer performance despite the additional computation when used for continued pretraining in another domain.
Periodic \(k\)-nearest-neighbor evaluation has been used to track representation quality during self-supervised training \citep{ye2019invariant,chen2021simsiam}.
In particular, for domain-specific continued pretraining on small or medium-sized datasets, periodically evaluating transfer performance on a validation set independent of the final test set and stopping when it plateaus may help limit computational cost.

\section{Limitations}
\label{sec:limitations}

\paragraph{Imbalances in the pretraining corpus and specimen provenance.}
InsideWood supplied approximately 70\% of the 102,031 light micrographs of wood used for pretraining.
Among the micrographs with a known anatomical plane, the transverse plane was the most common and the radial plane the least common.
We did not vary the proportions of images from different sources or anatomical planes, so it remains unclear how much these imbalances affected retrieval performance in each plane.
No pretraining image had exactly the same pixel values as a downstream evaluation image after preprocessing.
We also confirmed from specimen provenance that XDD and the pretraining corpus shared no individual trees. For ArchiWood, the available records do not establish whether the pretraining sources contain other micrographs of the same specimens.
Future work should develop pretraining corpora and evaluation benchmarks with metadata for every image, including the holding institution, specimen accession number, anatomical plane, and magnification.
These records would allow researchers to trace each pretraining image to its original specimen across sources and to verify that the benchmark and pretraining data share no specimens.

\paragraph{Model sizes, self-supervised learning methods, and training settings explored.}
We pretrained only ViT-S/16 with MSN on wood micrographs.
For comparisons with larger models and other self-supervised learning methods, we used publicly available general-purpose models.
It therefore remains unclear how increasing model size would affect performance when pretraining on the same wood micrographs, or how MSN would compare with other self-supervised learning methods when both the images and model size are held fixed.
We adapted some of the MSN training settings developed for natural images to grayscale wood micrographs, but explored only a limited range of settings.
Determining whether settings that worked for natural images are also suitable for wood micrographs requires systematically varying crop size, masking ratio, and the types and strengths of image augmentations, then comparing transfer performance on downstream tasks.

\paragraph{Transfer performance and the costs of data preparation and annotation.}
Self-supervised learning can draw on existing micrographs without using species labels during pretraining.
Reusing the resulting representations across tasks could reduce the effort needed to collect and image specimens and to annotate images for each task.
This is a potential benefit of self-supervised learning in general. We did not assess how much specimen preparation and species labeling effort could be saved while matching the identification accuracy of general-purpose models.
We froze all encoders for both downstream tasks, so it remains unclear how fine-tuning the encoders for each task would change the performance gap between models pretrained on wood micrographs and general-purpose models.
The potential for transfer to tissue segmentation and the detection of vessels and rays rests on qualitative comparisons of patch features within the same field of view.
We have yet to evaluate either the accuracy attainable on these tasks or the cost of the expert annotations needed to achieve it.

\section{Conclusions}
\label{sec:conclusions}

We used light micrographs of wood from specimen collections and public databases to learn representations by self-supervision, without using species labels during pretraining.
We evaluated the properties of these representations on two downstream tasks.
On XDD, we selected one reference tree per taxon and trained a linear classifier on the frozen features of one transverse micrograph per reference tree.
MSN-GW, obtained by continuing pretraining on wood micrographs from ImageNet-pretrained weights, gave the best results for ranking the correct species-level taxon among the top five predictions for micrographs from held-out trees of the same taxa.
On ArchiWood, the task was to retrieve the same specimen among candidates imaged in the same anatomical plane at another magnification.
MSN-W, pretrained from scratch on wood micrographs, achieved the highest score for ranking the correct specimen among the top five candidates.
In each task, the best-performing encoder on this measure was a small ViT-S/16 and outperformed all the general-purpose vision foundation models we evaluated, including ViT-B/16 and ViT-L/16 variants.
These results show the value of self-supervised pretraining for researchers who have their own domain-specific image collections, even when using a small model.

To verify the species declared for a log or a piece of sawn timber, examiners compare anatomical features visible in thin sections with those in reference specimens of known identity.
Training a classifier to shortlist candidates for these comparisons across many species entails costs for both data preparation and annotation.
Researchers must collect specimens from several trees per species, prepare and image thin sections, and assign species labels to the images.
Our finding that we could narrow the list of candidate taxa using only a few reference trees per taxon suggests that reusing representations learned from existing micrographs could reduce the effort required both to collect and image specimens and to label the images for new identification tasks.
We also found that with both encoders, regions with similar tissue structures within the same field of view tended to have similar patch features.
This observation suggests that these features could transfer to segmentation tasks that assign a tissue type to each pixel and to object detection tasks that locate vessels and rays.

Sharing pretrained encoders allows researchers working with different specimens and research questions to use the same representations as a starting point.
Different encoders performed best for species identification on held-out trees and for cross-magnification specimen retrieval.
We therefore released the weights for both MSN-GW and MSN-W, along with loading code and feature extraction examples, so that users can choose an encoder for their task.

\section*{Data availability}

The pretraining micrographs in Table~\ref{tab:image-counts} came from the \href{https://doi.org/10.5281/zenodo.235668}{Central African timber} dataset, the \href{https://db.ffpri.go.jp/WoodDB/JWDB-E/home.php}{Database of Japanese Woods}, \href{https://web.inf.ufpr.br/vri/databases/forest-species-database-microscopic/}{FSD~1.0 (microscopic)}, and \mbox{\href{https://insidewood.lib.ncsu.edu/search}{InsideWood}}.
We used \href{https://doi.org/10.14989/XDD_015}{XDD} for species identification and \href{https://zenodo.org/doi/10.18167/archiwood/1}{ArchiWood (Anatomy)} for cross-magnification specimen retrieval.

The code for pretraining and downstream evaluation is available on \href{https://github.com/Mantis-Ryuji/WoodMicroSSL-FewShot}{GitHub}.
\href{https://huggingface.co/mantis-ryuji/woodmicrossl}{Hugging Face} hosts the pretrained encoder weights, loading code, and feature extraction examples.

\section*{Acknowledgments}

For access to XDD, we acknowledge Collaborative Researches using Database, RISH, Kyoto University.

\clearpage
\arxivbibliography{refs}

\clearpage
\appendix
\arxivstartappendices
\providecommand{\arxivmainref}[2]{\ref{#1}}
\providecommand{\arxivmaincitet}[2]{\citet{#1}}
\section{Data collection, preprocessing, and quality control}
\label{app:data}

\begin{figure}[!ht]
  \arxivdottedfigurenumber
  \appendixfloatanchor{fig:app-pretraining-composition}
  \centering
  \includegraphics[width=\linewidth]{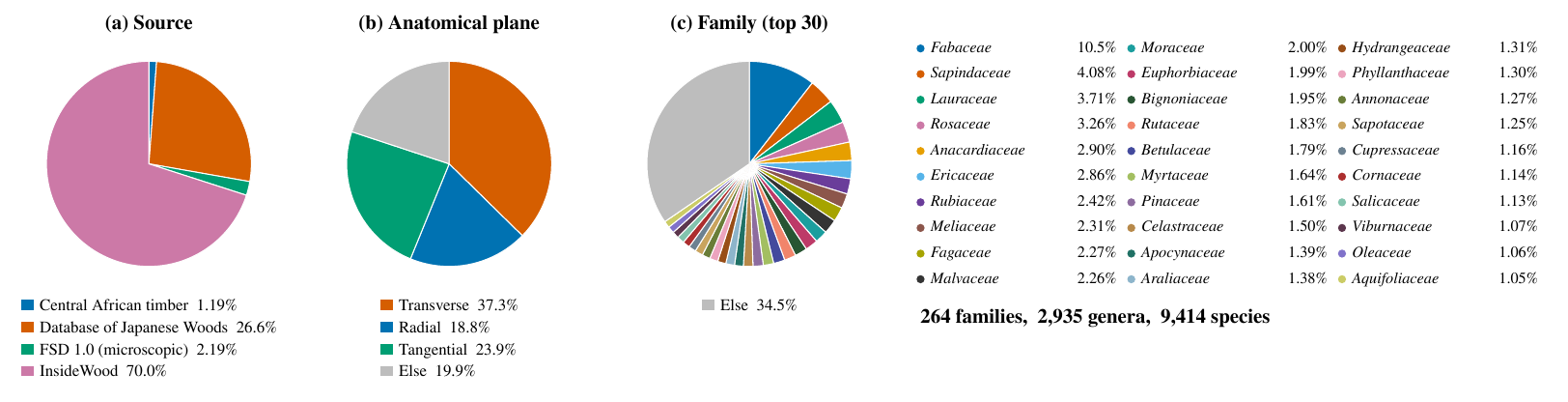}
  \caption{Composition of the retained pretraining images by (a) source, (b) anatomical plane, and (c) family. All percentages use the full corpus as their denominator. In (b), \emph{Else} denotes images without an assigned transverse, radial, or tangential plane. In (c), it groups all families outside the 30 with the most images. The species count gives the number of distinct genus--species name pairs for records with both names present.}
  \label{fig:app-pretraining-composition}
\end{figure}

The pretraining corpus comprised light micrographs of wood from the Central African timber dataset, the Database of Japanese Woods, FSD~1.0 (microscopic), and InsideWood (Figure~\ref{fig:app-pretraining-composition}).
We retrieved InsideWood metadata through Solr and the corresponding JPEG images by image ID through IIIF. We excluded records whose \emph{Type of Wood} field began with \emph{fossil} or whose \emph{View} field matched \emph{cross tangential and radial} after normalizing case and whitespace. Images without an assigned anatomical plane remained eligible for pretraining.

We converted color images to 8-bit grayscale. Because scale bars often appeared at the lower right, we cropped the largest square from the upper left of each rectangular source image. Some scale bars remained after cropping. When needed, we resized the squares to \(600\times600\) pixels by antialiased bicubic interpolation. XDD images already had this size and grayscale format.

We automatically excluded pretraining images with constant pixel intensity. We selected images for visual review based on low pixel-intensity standard deviation, a narrow intensity range, or a high proportion of pixels at a single intensity. We retained low-contrast images with discernible wood tissue. We excluded individual images in which background occupied most of the field or a large uniform black rectangle covered the lower part of the image. We found no exact pixel matches within or between the retained pretraining, XDD, and ArchiWood images. Because we lacked metadata linking specimens across ArchiWood and the pretraining sources, we could not determine whether both collections included images of different fields of view from the same specimen.

\clearpage
\section{MSN pretraining on light micrographs of wood}
\label{app:pretraining}

\subsection{Initialization and training procedure}
\label{app:pretraining-procedure}

Section~\arxivmainref{sec:msn-pretraining}{3.2} of the main text shows the teacher and student inputs and defines the MSN objective. Table~\ref{tab:app-pretraining-settings} gives the settings for the seven wood pretraining runs. For MSN-GW and MSN-GW800, we loaded the backbone of the published MSN-G teacher, pretrained on ImageNet-1K. Each run started with a fresh projection head, prototypes, and optimizer. We copied the initialized student to the teacher before training. For each of the three seeds, MSN-W and MSN-GW shared the image order, augmentations, and patch masks. MSN-GW800 started independently from MSN-G with seed~0 and its own 800-epoch schedule.

\begin{table}[!ht]
  \appendixfloatanchor{tab:app-pretraining-settings}
  \caption{Initialization and optimization of the ViT-S/16 encoders on 102,031 light micrographs of wood. The final learning rate is the value used for the last optimizer update.}
  \label{tab:app-pretraining-settings}
  \centering
  \small
  \begin{tabular}{@{}llll@{}}
    \toprule
    Setting & MSN-W & MSN-GW & MSN-GW800 \\
    \midrule
    Initial backbone & Random & MSN-G teacher & MSN-G teacher \\
    Epochs & 300 & 300 & 800 \\
    Seeds & 0, 1, 2 & 0, 1, 2 & 0 \\
    Updates per run & 29,700 & 29,700 & 79,200 \\
    Final learning rate & $1.0422\times10^{-4}$ & $1.0422\times10^{-4}$ & $9.9224\times10^{-5}$ \\
    \midrule
    Parameters optimized by AdamW & \multicolumn{3}{l}{Student backbone, projection head, and 1,024 prototypes} \\
    AdamW coefficients & \multicolumn{3}{l}{$\beta_1=0.9$, $\beta_2=0.999$, $\epsilon=10^{-8}$} \\
    Source images per microbatch & \multicolumn{3}{l}{64 on one GPU} \\
    Source images per update & \multicolumn{3}{l}{$16$ microbatches $\times$ 64 images $=1{,}024$} \\
    Student predictions per microbatch & \multicolumn{3}{l}{$64$ images $\times$ 11 crops $=704$} \\
    Prototype assignments & \multicolumn{3}{l}{Shared temperature 0.1} \\
                          & \multicolumn{3}{l}{Teacher target sharpening parameter 0.25, 3 Sinkhorn iterations} \\
    Downstream encoder & \multicolumn{3}{l}{Teacher backbone at the final epoch} \\
    \bottomrule
  \end{tabular}
\end{table}

\paragraph{Learning rate, weight decay, and teacher momentum.}
We used the MSN schedules described by \arxivmaincitet{assran2022msn}{\href{https://doi.org/10.1007/978-3-031-19821-2_26}{Assran et al.~(2022)}} (\href{https://www.ecva.net/papers/eccv_2022/papers_ECCV/papers/136910442-supp.pdf\#page=2}{Supplement, Section~C.1}). The equations below follow the \href{https://github.com/facebookresearch/msn/blob/4388dc1eadbe3042b85d3296d41b9b207656e043/src/utils.py\#L67-L131}{update rules} and \href{https://github.com/facebookresearch/msn/blob/4388dc1eadbe3042b85d3296d41b9b207656e043/configs/pretrain/msn_vits16.yaml\#L39-L47}{ViT-S/16 settings} in the authors' implementation (commit \texttt{4388dc1}). In our runs, the schedules advanced with each successful AdamW update.

We shuffled the images each epoch and used \(J=99\) full updates, omitting the remaining 655 images for that epoch. For a run of \(E\in\{300,800\}\) epochs, let \(Q=JE\) be the number of updates, \(W=15J\) the warmup length, and \(H=1.25Q\) the \href{https://github.com/facebookresearch/msn/blob/4388dc1eadbe3042b85d3296d41b9b207656e043/src/msn_train.py\#L547-L560}{schedule horizon used in MSN}. Let \(n=1,\ldots,Q\) index the updates and \(c(u)=(1+\cos(\pi u))/2\). With \(\eta_{\mathrm{start}}=2\times10^{-4}\), \(\eta_{\mathrm{peak}}=10^{-3}\), and \(\eta_{\mathrm{target}}=10^{-6}\), the learning rate followed a linear warmup and then cosine decay according to
\begin{equation}
  \eta_n =
  \begin{cases}
    \eta_{\mathrm{start}}+(\eta_{\mathrm{peak}}-\eta_{\mathrm{start}})\dfrac{n}{W},
      & n<W,\\[4pt]
    \eta_{\mathrm{target}}+(\eta_{\mathrm{peak}}-\eta_{\mathrm{target}})
      c\!\left(\dfrac{n-W}{H-W}\right), & n\ge W.
  \end{cases}
  \label{eq:app-schedule-lr}
\end{equation}
For parameters subject to weight decay, we used \(\lambda_n\) below. Biases, batch-normalization parameters, other one-dimensional parameters, and prototypes had zero weight decay. The \href{https://github.com/facebookresearch/msn/blob/4388dc1eadbe3042b85d3296d41b9b207656e043/src/msn_train.py\#L253-L255}{teacher's exponential moving average} used coefficient \(m_n\), indexed by the number \(n-1\) of previously completed updates.
\begin{align}
  \lambda_n &= 0.4-0.36\,c\!\left(\frac{n}{H}\right), \label{eq:app-schedule-wd}\\
  m_n &= 0.996+0.004\,\frac{n-1}{H}. \label{eq:app-schedule-ema}
\end{align}
Training ended at \(n=Q=0.8H\). Table~\ref{tab:app-pretraining-settings} gives the learning rate at that update. For both run lengths, the final weight decay and teacher momentum rounded to 0.36562 and 0.99920, respectively.

The teacher received one unmasked global crop. The student received the second global crop with about 15\% of its patches removed and ten unmasked local crops. We used horizontal flips with probability 0.5, brightness and contrast jitter with probability 0.8 (factors sampled from 0.6 to 1.4), and Gaussian blur with probability 0.5 (radius sampled from 0.1 to 2.0 pixels).

\clearpage
\subsection{Loss during pretraining}
\label{app:pretraining-loss}

\begin{figure}[!ht]
  \appendixfloatanchor{fig:app-training-loss}
  \centering
  \begin{minipage}{0.94\linewidth}
    \textbf{(a)}\par
    \includegraphics[width=\linewidth]{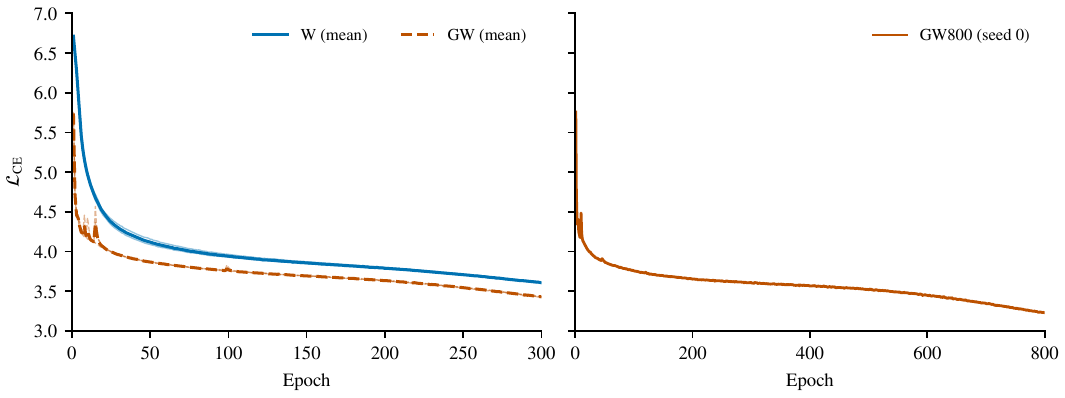}\par
    \textbf{(b)}\par
    \includegraphics[width=\linewidth]{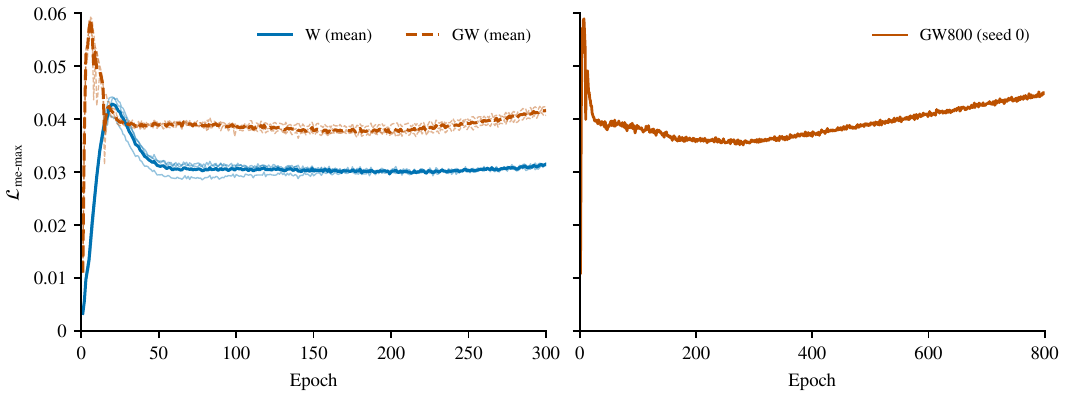}
  \end{minipage}
  \caption{Epoch means of (a) the cross-entropy and (b) the me-max term during MSN pretraining. In each row, the left panel shows the three individual runs (thin lines) and their mean (thick line) for MSN-W (W, solid) and MSN-GW (GW, dashed). The right panel shows the single 800-epoch run of MSN-GW800 (GW800, seed~0).}
  \label{fig:app-training-loss}
\end{figure}

We balanced the teacher targets using Sinkhorn iterations within each microbatch of 64 source images and evaluated both terms of Eq.~(\arxivmainref{eq:msn-loss}{2}) over that microbatch. The cross-entropy term averaged the loss over all 704 student predictions against their corresponding teacher targets. The me-max term measured the Kullback--Leibler divergence of the mean of the 704 student assignment distributions from a uniform distribution over the prototypes. We averaged gradients over 16 microbatches per update. Figure~\ref{fig:app-training-loss} shows the epoch means of the two terms, obtained by averaging the 16 microbatch values within each update and then the 99 updates in each epoch. Section~\arxivmainref{sec:downstream-results}{5.1} of the main text reports downstream performance after 300 and 800 epochs.

\clearpage
\section{Species identification results on XDD}
\label{app:xdd}

We classified individual transverse micrographs from held-out trees of the same taxa as the reference trees. The tables compare 20 conditions across ViT-S/16, ViT-B/16, and ViT-L/16. We split the data by individual tree and used the same 30 splits for all encoders and both classifiers.

Let \(y(x)\) be the true species-level taxon of image \(x\), and let \(m_r\) map that taxon to its group at rank \(r\) (species level, genus, or family). At the species level, \(m_r\) is the identity. For a given split with \(s\) reference trees per taxon, let \(\mathcal{C}_{s,r}\) be the set of true groups at rank \(r\) in the test set, and let \(\mathcal{T}_{s,r,g}\) be the set of test images belonging to group \(g\). At the species level, these are the sets \(\mathcal{C}_s\) and \(\mathcal{T}_{s,c}\) of Eq.~(\arxivmainref{eq:xdd-balanced-accuracy}{3}) in the main text. For a per-image success indicator \(h(x)\), the balanced score is
\begin{equation}
  \mathrm{B.\,Score}^{(s)}_r[h(x)]
  = \frac{1}{|\mathcal{C}_{s,r}|}\sum_{g\in\mathcal{C}_{s,r}}
      \frac{1}{|\mathcal{T}_{s,r,g}|}\sum_{x\in\mathcal{T}_{s,r,g}} h(x).
  \label{eq:app-balanced-score}
\end{equation}
Each true group thus receives equal weight, regardless of its number of test images.

For either classifier, let \(\hat y(x)\) be its top-ranked species-level prediction. The linear probe ranks distinct species-level taxa by their logistic regression scores. The weighted \(k\)-nearest neighbors classifier ranks reference images by cosine similarity to \(x\). At \(s\) shots it predicts the taxon with the largest total vote among the \(k=s\) nearest images. Each vote is proportional to \(\exp(c/\tau)\), where \(c\) is cosine similarity and \(\tau=0.07\) is the temperature. Mapping the winning taxon to rank \(r\) gives Top-1 Balanced Accuracy,
\begin{equation}
  \mathrm{B.\,Acc.}^{(s)}_{r,1}
  = \mathrm{B.\,Score}^{(s)}_r\!\left[\mathbf{1}\{m_r(\hat y(x))=m_r(y(x))\}\right].
  \label{eq:app-rank-top1}
\end{equation}

For each test image \(x\), the linear probe returns the set \(\mathcal{P}_{s,5}(x)\) of its five highest-scoring distinct species-level taxa. At every shot count \(s\), \(\mathcal{N}_{s,5}(x)\) contains the five reference images with the highest cosine similarity to \(x\). In either case, the test image counts as one hit if any candidate matches its true group at rank \(r\).
\begin{align}
  \mathrm{B.\,Hit}^{(s)}_{r,5}(\text{predicted taxa}) &=
    \mathrm{B.\,Score}^{(s)}_r\!\left[\mathbf{1}\{\exists c\in\mathcal{P}_{s,5}(x):
       m_r(c)=m_r(y(x))\}\right],\label{eq:app-taxa-top5}\\
  \mathrm{B.\,Hit}^{(s)}_{r,5}(\text{reference images}) &=
    \mathrm{B.\,Score}^{(s)}_r\!\left[\mathbf{1}\{\exists z\in\mathcal{N}_{s,5}(x):
       m_r(y(z))=m_r(y(x))\}\right].\label{eq:app-images-hit5}
\end{align}
At the species level, Eq.~\eqref{eq:app-taxa-top5} gives Top-5 Balanced Accuracy, \(\mathrm{B.\,Acc.}^{(s)}_5\), as in the main text. At the genus level it gives Genus-level Balanced Hit@5 (top five predicted species-level taxa). Taxa from the same genus each occupy one of the five positions. Equation~\eqref{eq:app-images-hit5} gives Balanced Hit@5 (top five reference images) at the species or genus level. Images with the same label each occupy one position. We added the reference-image metric as an exploratory measure after reviewing the initial nearest-neighbor results.

For Random, MSN-W, and MSN-GW, we averaged each metric across seeds 0, 1, and 2 within each split. For each other condition, we used the single checkpoint's score for that split. The tables report the mean (\%) and sample standard deviation (percentage points) across the 30 splits. Each column's highest mean is bold and shaded blue.

\clearpage
\subsection{Taxa eligible at each shot count}
\label{app:xdd-eligible}
For \(s\) shots, a taxon required at least \(s+1\) trees. At one, two, and five shots, 73, 60, and 33 taxa qualified, respectively. We selected one transverse micrograph per reference tree and tested on all images from the remaining trees of each eligible taxon.

\paragraph{Linear probing.}\leavevmode\par
We fitted multinomial logistic regression without an intercept to the frozen features of the \(N\) reference images, with an \(\ell_2\) regularization coefficient of \(0.0025/N\). Tables~\ref{tab:app-xdd-logistic-main-species}--\ref{tab:app-xdd-logistic-main-family} give the species-, genus-, and family-level results.

\begin{appendixresulttable}{\textbf{Species-level} identification on XDD using linear probing for the taxa eligible at each shot count.}{tab:app-xdd-logistic-main-species}
  \begin{resulttabular}{6}
    \toprule
    & \multicolumn{2}{c}{1-shot (73 taxa)} & \multicolumn{2}{c}{2-shot (60 taxa)} & \multicolumn{2}{c}{5-shot (33 taxa)} \\
    \cmidrule(lr){2-3}\cmidrule(lr){4-5}\cmidrule(l){6-7}
    Model & Top-1 & Top-5 & Top-1 & Top-5 & Top-1 & Top-5 \\
    \appendixmodelgroup{7}{ViT-S/16}
    MoCo~v3 & $38.15 \pm 2.01$ & $73.76 \pm 1.93$ & $50.56 \pm 1.99$ & $86.71 \pm 1.52$ & $62.94 \pm 2.47$ & $96.04 \pm 0.98$ \\
    MAE & $29.26 \pm 1.71$ & $64.80 \pm 2.11$ & $41.96 \pm 2.34$ & $80.66 \pm 1.41$ & $53.76 \pm 2.25$ & $92.80 \pm 1.40$ \\
    iBOT & $38.98 \pm 2.16$ & $75.49 \pm 1.95$ & $52.66 \pm 2.14$ & $88.49 \pm 1.59$ & \bestresult{64.93}{2.07} & $96.49 \pm 1.13$ \\
    MSN-G & $38.43 \pm 2.35$ & $73.97 \pm 1.80$ & $51.87 \pm 1.95$ & $86.90 \pm 1.52$ & $62.65 \pm 2.25$ & $95.77 \pm 1.14$ \\
    DINOv3 & $36.70 \pm 1.99$ & $71.99 \pm 2.07$ & $49.78 \pm 2.77$ & $86.07 \pm 1.51$ & $63.00 \pm 2.64$ & $95.02 \pm 1.06$ \\
    MSN-W & $40.41 \pm 1.44$ & $78.51 \pm 1.59$ & $50.59 \pm 2.34$ & $88.20 \pm 1.63$ & $61.87 \pm 2.35$ & $96.09 \pm 0.97$ \\
    MSN-GW & \bestresult{42.26}{2.58} & \bestresult{84.88}{1.55} & $53.16 \pm 2.17$ & \bestresult{93.41}{0.98} & $63.30 \pm 1.86$ & \bestresult{97.63}{0.77} \\
    MSN-GW800 & $38.16 \pm 2.16$ & $79.90 \pm 2.13$ & $50.23 \pm 2.23$ & $89.20 \pm 1.94$ & $62.22 \pm 2.43$ & $97.02 \pm 0.98$ \\
    Random & $5.76 \pm 0.52$ & $20.07 \pm 1.24$ & $8.79 \pm 0.62$ & $28.31 \pm 1.42$ & $14.80 \pm 1.20$ & $45.39 \pm 1.43$ \\
    \appendixmodelgroup{7}{ViT-B/16}
    MoCo~v3 & $38.54 \pm 2.04$ & $74.53 \pm 1.82$ & $52.07 \pm 2.17$ & $87.64 \pm 1.41$ & $63.93 \pm 2.56$ & $96.12 \pm 0.93$ \\
    MAE & $34.48 \pm 1.62$ & $67.62 \pm 1.87$ & $48.05 \pm 1.88$ & $82.23 \pm 1.58$ & $58.21 \pm 2.43$ & $94.27 \pm 1.35$ \\
    iBOT (1K teacher) & $38.91 \pm 2.31$ & $75.65 \pm 1.75$ & $52.94 \pm 2.32$ & $88.08 \pm 1.29$ & $64.66 \pm 2.30$ & $96.47 \pm 1.25$ \\
    iBOT (22K student) & $35.78 \pm 2.00$ & $70.95 \pm 2.42$ & $49.85 \pm 2.27$ & $85.61 \pm 1.45$ & $62.74 \pm 2.23$ & $95.48 \pm 1.15$ \\
    MSN-G & $39.20 \pm 2.11$ & $75.41 \pm 1.85$ & $52.95 \pm 2.02$ & $88.16 \pm 1.65$ & $64.69 \pm 2.30$ & $96.03 \pm 0.94$ \\
    DINOv3 & $35.66 \pm 2.10$ & $70.46 \pm 2.05$ & $48.93 \pm 1.96$ & $85.01 \pm 1.35$ & $60.82 \pm 2.56$ & $94.05 \pm 0.97$ \\
    \appendixmodelgroup{7}{ViT-L/16}
    MAE & $37.06 \pm 2.00$ & $72.57 \pm 1.77$ & $51.26 \pm 1.95$ & $86.77 \pm 1.45$ & $61.72 \pm 2.43$ & $95.39 \pm 0.89$ \\
    iBOT (1K teacher) & $37.70 \pm 1.94$ & $74.02 \pm 1.59$ & $51.62 \pm 2.19$ & $86.96 \pm 1.32$ & $63.90 \pm 2.13$ & $96.15 \pm 1.26$ \\
    iBOT (22K student) & $37.22 \pm 2.02$ & $72.46 \pm 1.82$ & $49.69 \pm 2.61$ & $85.31 \pm 1.49$ & $61.91 \pm 1.85$ & $94.64 \pm 1.24$ \\
    MSN-G & $39.92 \pm 2.48$ & $77.14 \pm 1.75$ & \bestresult{53.97}{1.93} & $89.21 \pm 1.25$ & $64.73 \pm 2.13$ & $96.65 \pm 1.02$ \\
    DINOv3 & $30.44 \pm 1.77$ & $64.61 \pm 2.33$ & $43.01 \pm 2.33$ & $80.15 \pm 1.60$ & $55.38 \pm 2.22$ & $91.53 \pm 1.66$ \\
    \bottomrule
  \end{resulttabular}
  \appendixtablenote{Each shot contributes one transverse micrograph per taxon from a distinct reference tree. Top-1 and Top-5 denote Top-1 and Top-5 Balanced Accuracy. Values are means (\%) \(\pm\) sample standard deviations (percentage points) across the 30 splits. Within each split, we averaged the scores for seeds 0, 1, and 2 for Random, MSN-W, and MSN-GW and used one checkpoint for each other condition. Shaded cells show the highest mean in each column in bold. The iBOT labels 1K and 22K refer to ImageNet-1K and ImageNet-22K, respectively.}
\end{appendixresulttable}

\begin{appendixresulttable}{\textbf{Genus-level} identification on XDD using linear probing for the taxa eligible at each shot count.}{tab:app-xdd-logistic-main-genus}
  \begin{resulttabular}{6}
    \toprule
    & \multicolumn{2}{c}{1-shot (28 genera)} & \multicolumn{2}{c}{2-shot (25 genera)} & \multicolumn{2}{c}{5-shot (18 genera)} \\
    \cmidrule(lr){2-3}\cmidrule(lr){4-5}\cmidrule(l){6-7}
    Model & Top-1 & Hit@5 & Top-1 & Hit@5 & Top-1 & Hit@5 \\
    \appendixmodelgroup{7}{ViT-S/16}
    MoCo~v3 & $53.92 \pm 3.29$ & $84.29 \pm 3.10$ & $69.66 \pm 2.68$ & $93.67 \pm 1.46$ & $79.77 \pm 2.32$ & $98.55 \pm 0.70$ \\
    MAE & $41.38 \pm 3.42$ & $74.80 \pm 3.51$ & $57.77 \pm 2.74$ & $88.87 \pm 1.81$ & $70.44 \pm 1.93$ & $96.34 \pm 1.11$ \\
    iBOT & $56.15 \pm 3.74$ & $86.47 \pm 2.61$ & $71.03 \pm 2.70$ & $94.93 \pm 1.44$ & $82.33 \pm 2.30$ & $98.91 \pm 0.63$ \\
    MSN-G & $54.89 \pm 3.35$ & $85.28 \pm 2.74$ & $70.50 \pm 2.89$ & $94.21 \pm 1.53$ & $80.38 \pm 2.39$ & $98.52 \pm 0.66$ \\
    DINOv3 & $53.40 \pm 3.14$ & $83.67 \pm 2.40$ & $68.24 \pm 3.19$ & $93.69 \pm 1.68$ & $81.05 \pm 2.33$ & $98.59 \pm 0.76$ \\
    MSN-W & $58.78 \pm 3.17$ & $89.94 \pm 2.17$ & $68.08 \pm 2.94$ & $94.96 \pm 1.10$ & $78.41 \pm 2.72$ & $97.93 \pm 1.07$ \\
    MSN-GW & \bestresult{64.60}{3.78} & \bestresult{94.11}{1.99} & $72.57 \pm 2.40$ & \bestresult{97.07}{0.89} & $79.52 \pm 2.18$ & $98.45 \pm 0.87$ \\
    MSN-GW800 & $59.86 \pm 4.88$ & $89.24 \pm 2.70$ & $70.19 \pm 2.67$ & $94.61 \pm 1.43$ & $77.44 \pm 2.93$ & $97.62 \pm 1.19$ \\
    Random & $9.59 \pm 0.96$ & $30.48 \pm 2.15$ & $13.03 \pm 1.09$ & $39.36 \pm 2.14$ & $20.37 \pm 1.29$ & $52.54 \pm 2.01$ \\
    \appendixmodelgroup{7}{ViT-B/16}
    MoCo~v3 & $55.42 \pm 3.01$ & $85.25 \pm 2.70$ & $71.58 \pm 2.37$ & $94.75 \pm 1.37$ & $81.48 \pm 2.58$ & $98.78 \pm 0.66$ \\
    MAE & $47.01 \pm 3.02$ & $75.67 \pm 2.93$ & $62.24 \pm 2.90$ & $88.89 \pm 1.73$ & $74.78 \pm 2.45$ & $96.91 \pm 0.83$ \\
    iBOT (1K teacher) & $55.62 \pm 3.02$ & $86.66 \pm 2.39$ & $71.44 \pm 2.23$ & $95.18 \pm 1.16$ & $81.78 \pm 2.44$ & \bestresult{99.03}{0.52} \\
    iBOT (22K student) & $51.03 \pm 3.30$ & $82.26 \pm 3.53$ & $67.42 \pm 2.74$ & $93.53 \pm 1.50$ & $81.40 \pm 2.23$ & $98.34 \pm 0.94$ \\
    MSN-G & $55.48 \pm 3.29$ & $85.14 \pm 2.71$ & $71.33 \pm 2.48$ & $94.30 \pm 1.34$ & $81.42 \pm 2.81$ & $98.58 \pm 0.71$ \\
    DINOv3 & $51.05 \pm 2.92$ & $81.57 \pm 2.67$ & $66.77 \pm 2.20$ & $92.89 \pm 1.53$ & $79.22 \pm 2.39$ & $98.06 \pm 0.72$ \\
    \appendixmodelgroup{7}{ViT-L/16}
    MAE & $51.99 \pm 2.98$ & $82.94 \pm 2.73$ & $68.26 \pm 2.38$ & $93.40 \pm 1.34$ & $78.09 \pm 2.31$ & $98.23 \pm 0.74$ \\
    iBOT (1K teacher) & $54.29 \pm 3.30$ & $86.52 \pm 2.23$ & $70.20 \pm 2.66$ & $94.93 \pm 1.28$ & $81.88 \pm 2.39$ & $98.66 \pm 0.80$ \\
    iBOT (22K student) & $53.72 \pm 2.58$ & $84.28 \pm 2.06$ & $68.74 \pm 2.34$ & $93.96 \pm 1.26$ & $81.63 \pm 2.18$ & $98.46 \pm 0.82$ \\
    MSN-G & $57.09 \pm 3.25$ & $87.13 \pm 2.51$ & \bestresult{72.83}{2.55} & $94.93 \pm 1.33$ & \bestresult{82.39}{2.23} & $98.99 \pm 0.49$ \\
    DINOv3 & $44.09 \pm 2.63$ & $76.53 \pm 2.97$ & $59.59 \pm 2.28$ & $89.24 \pm 1.74$ & $73.94 \pm 2.06$ & $96.73 \pm 0.96$ \\
    \bottomrule
  \end{resulttabular}
  \appendixtablenote{Top-1 denotes Top-1 Balanced Accuracy. Hit@5 denotes Genus-level Balanced Hit@5 (top five predicted species-level taxa). Values are means (\%) \(\pm\) sample standard deviations (percentage points) across the 30 splits. Within each split, we averaged the scores for seeds 0, 1, and 2 for Random, MSN-W, and MSN-GW and used one checkpoint for each other condition. Shaded cells show the highest mean in each column in bold.}
\end{appendixresulttable}

\begin{appendixresulttable}{\textbf{Family-level} identification on XDD using linear probing for the taxa eligible at each shot count.}{tab:app-xdd-logistic-main-family}
  \begin{resulttabular}{3}
    \toprule
    Model & 1-shot (7 families) & 2-shot (7 families) & 5-shot (6 families) \\
    \appendixmodelgroup{4}{ViT-S/16}
    MoCo~v3 & $80.66 \pm 2.12$ & $86.12 \pm 2.26$ & $92.04 \pm 1.76$ \\
    MAE & $68.82 \pm 2.69$ & $75.42 \pm 2.40$ & $83.72 \pm 1.90$ \\
    iBOT & $82.20 \pm 2.26$ & $87.40 \pm 1.88$ & $93.54 \pm 2.13$ \\
    MSN-G & $80.54 \pm 2.32$ & $85.92 \pm 1.53$ & $91.18 \pm 1.89$ \\
    DINOv3 & $81.61 \pm 1.70$ & $87.38 \pm 1.96$ & $93.82 \pm 2.06$ \\
    MSN-W & $84.39 \pm 1.77$ & $88.12 \pm 1.92$ & $92.11 \pm 1.63$ \\
    MSN-GW & \bestresult{87.23}{1.23} & \bestresult{89.93}{1.16} & $92.26 \pm 1.57$ \\
    MSN-GW800 & $82.51 \pm 1.94$ & $86.28 \pm 1.46$ & $89.73 \pm 2.53$ \\
    Random & $26.50 \pm 1.38$ & $29.89 \pm 1.40$ & $35.33 \pm 1.72$ \\
    \appendixmodelgroup{4}{ViT-B/16}
    MoCo~v3 & $81.58 \pm 2.07$ & $86.90 \pm 1.70$ & $92.84 \pm 1.98$ \\
    MAE & $74.40 \pm 1.94$ & $80.99 \pm 1.83$ & $88.25 \pm 2.23$ \\
    iBOT (1K teacher) & $81.43 \pm 2.16$ & $87.62 \pm 1.83$ & $93.08 \pm 2.28$ \\
    iBOT (22K student) & $78.92 \pm 2.25$ & $85.82 \pm 2.05$ & $93.17 \pm 2.10$ \\
    MSN-G & $81.55 \pm 2.16$ & $86.76 \pm 1.58$ & $92.15 \pm 2.19$ \\
    DINOv3 & $78.92 \pm 2.32$ & $86.13 \pm 1.73$ & $91.74 \pm 2.23$ \\
    \appendixmodelgroup{4}{ViT-L/16}
    MAE & $79.66 \pm 2.01$ & $85.43 \pm 2.06$ & $90.40 \pm 1.83$ \\
    iBOT (1K teacher) & $81.75 \pm 2.09$ & $87.89 \pm 1.60$ & $93.65 \pm 2.31$ \\
    iBOT (22K student) & $80.81 \pm 2.26$ & $87.58 \pm 1.51$ & \bestresult{94.10}{1.91} \\
    MSN-G & $82.57 \pm 1.73$ & $87.99 \pm 1.64$ & $93.35 \pm 1.74$ \\
    DINOv3 & $72.47 \pm 2.20$ & $81.14 \pm 1.98$ & $89.41 \pm 1.78$ \\
    \bottomrule
  \end{resulttabular}
  \appendixtablenote{The columns report Top-1 Balanced Accuracy. Values are means (\%) \(\pm\) sample standard deviations (percentage points) across the 30 splits. Within each split, we averaged the scores for seeds 0, 1, and 2 for Random, MSN-W, and MSN-GW and used one checkpoint for each other condition. Shaded cells show the highest mean in each column in bold.}
\end{appendixresulttable}

\paragraph{Weighted \(k\)-nearest neighbors.}\leavevmode\par
Tables~\ref{tab:app-xdd-knn-main-species}--\ref{tab:app-xdd-knn-main-family} give the results for the same reference and test images at each shot count.

\begin{appendixresulttable}{\textbf{Species-level} identification on XDD using weighted \textit{k}-nearest neighbors for the taxa eligible at each shot count.}{tab:app-xdd-knn-main-species}
  \begin{resulttabular}{6}
    \toprule
    & \multicolumn{2}{c}{1-shot (73 taxa)} & \multicolumn{2}{c}{2-shot (60 taxa)} & \multicolumn{2}{c}{5-shot (33 taxa)} \\
    \cmidrule(lr){2-3}\cmidrule(lr){4-5}\cmidrule(l){6-7}
    Model & Top-1 & Hit@5 & Top-1 & Hit@5 & Top-1 & Hit@5 \\
    \appendixmodelgroup{7}{ViT-S/16}
    MoCo~v3 & $36.00 \pm 1.93$ & $70.60 \pm 2.41$ & $45.12 \pm 2.37$ & $79.89 \pm 1.76$ & $54.68 \pm 2.14$ & $88.56 \pm 1.60$ \\
    MAE & $31.13 \pm 1.84$ & $62.71 \pm 2.39$ & $40.82 \pm 1.84$ & $74.04 \pm 1.80$ & $49.04 \pm 2.59$ & $82.96 \pm 1.80$ \\
    iBOT & $37.51 \pm 2.44$ & $73.81 \pm 2.02$ & $46.88 \pm 2.54$ & $82.30 \pm 1.72$ & \bestresult{57.37}{1.80} & $89.63 \pm 1.78$ \\
    MSN-G & $37.14 \pm 2.46$ & $72.32 \pm 2.24$ & $46.68 \pm 2.07$ & $80.77 \pm 2.07$ & $56.12 \pm 2.04$ & $88.77 \pm 1.69$ \\
    DINOv3 & $35.25 \pm 1.99$ & $69.70 \pm 2.08$ & $44.35 \pm 2.35$ & $80.18 \pm 1.60$ & $56.06 \pm 2.21$ & $88.16 \pm 1.48$ \\
    MSN-W & $37.01 \pm 1.46$ & $75.60 \pm 1.76$ & $42.53 \pm 2.23$ & $78.44 \pm 2.29$ & $49.17 \pm 1.81$ & $85.35 \pm 1.54$ \\
    MSN-GW & \bestresult{39.22}{2.53} & \bestresult{82.17}{1.54} & $47.31 \pm 1.91$ & \bestresult{84.82}{1.57} & $53.33 \pm 1.37$ & $88.43 \pm 1.25$ \\
    MSN-GW800 & $35.24 \pm 2.36$ & $77.45 \pm 2.26$ & $45.10 \pm 2.40$ & $80.53 \pm 2.58$ & $52.03 \pm 2.25$ & $87.22 \pm 2.04$ \\
    Random & $5.47 \pm 0.59$ & $18.14 \pm 1.41$ & $7.82 \pm 0.73$ & $24.11 \pm 1.28$ & $10.97 \pm 1.01$ & $33.73 \pm 1.54$ \\
    \appendixmodelgroup{7}{ViT-B/16}
    MoCo~v3 & $37.01 \pm 2.19$ & $72.65 \pm 2.07$ & $46.82 \pm 1.85$ & $81.48 \pm 1.64$ & $56.33 \pm 1.98$ & $89.09 \pm 1.63$ \\
    MAE & $33.05 \pm 2.07$ & $63.21 \pm 2.23$ & $42.56 \pm 2.50$ & $74.34 \pm 2.04$ & $49.73 \pm 1.85$ & $84.29 \pm 1.80$ \\
    iBOT (1K teacher) & $37.34 \pm 2.29$ & $73.45 \pm 1.82$ & $46.78 \pm 2.18$ & $81.69 \pm 1.38$ & $57.34 \pm 2.06$ & \bestresult{89.70}{1.72} \\
    iBOT (22K student) & $33.89 \pm 1.90$ & $67.53 \pm 2.41$ & $42.72 \pm 2.31$ & $77.91 \pm 1.75$ & $54.83 \pm 1.94$ & $87.79 \pm 1.58$ \\
    MSN-G & $37.62 \pm 2.18$ & $72.61 \pm 2.12$ & $47.45 \pm 1.97$ & $81.53 \pm 1.91$ & $56.17 \pm 1.72$ & $89.01 \pm 1.47$ \\
    DINOv3 & $33.66 \pm 2.06$ & $67.67 \pm 1.97$ & $42.41 \pm 2.30$ & $77.97 \pm 1.58$ & $52.26 \pm 2.18$ & $85.48 \pm 1.99$ \\
    \appendixmodelgroup{7}{ViT-L/16}
    MAE & $35.45 \pm 2.29$ & $69.06 \pm 2.34$ & $46.01 \pm 2.35$ & $80.23 \pm 2.14$ & $55.35 \pm 2.11$ & $87.69 \pm 1.30$ \\
    iBOT (1K teacher) & $35.97 \pm 2.22$ & $71.45 \pm 1.73$ & $45.21 \pm 2.08$ & $80.53 \pm 1.88$ & $56.91 \pm 2.04$ & $88.87 \pm 1.44$ \\
    iBOT (22K student) & $35.02 \pm 2.06$ & $69.75 \pm 1.93$ & $43.43 \pm 2.51$ & $78.58 \pm 1.96$ & $54.18 \pm 1.96$ & $86.89 \pm 1.55$ \\
    MSN-G & $38.57 \pm 2.67$ & $74.72 \pm 1.87$ & \bestresult{48.12}{2.38} & $82.50 \pm 1.62$ & $56.07 \pm 1.85$ & $89.32 \pm 1.61$ \\
    DINOv3 & $28.42 \pm 1.93$ & $61.25 \pm 2.60$ & $35.62 \pm 1.71$ & $70.96 \pm 1.80$ & $44.97 \pm 1.94$ & $79.33 \pm 2.01$ \\
    \bottomrule
  \end{resulttabular}
  \appendixtablenote{Top-1 denotes Top-1 Balanced Accuracy. Hit@5 denotes Balanced Hit@5 (top five reference images). Values are means (\%) \(\pm\) sample standard deviations (percentage points) across the 30 splits. Within each split, we averaged the scores for seeds 0, 1, and 2 for Random, MSN-W, and MSN-GW and used one checkpoint for each other condition. Shaded cells show the highest mean in each column in bold.}
\end{appendixresulttable}

\begin{appendixresulttable}{\textbf{Genus-level} identification on XDD using weighted \textit{k}-nearest neighbors for the taxa eligible at each shot count.}{tab:app-xdd-knn-main-genus}
  \begin{resulttabular}{6}
    \toprule
    & \multicolumn{2}{c}{1-shot (28 genera)} & \multicolumn{2}{c}{2-shot (25 genera)} & \multicolumn{2}{c}{5-shot (18 genera)} \\
    \cmidrule(lr){2-3}\cmidrule(lr){4-5}\cmidrule(l){6-7}
    Model & Top-1 & Hit@5 & Top-1 & Hit@5 & Top-1 & Hit@5 \\
    \appendixmodelgroup{7}{ViT-S/16}
    MoCo~v3 & $50.94 \pm 3.44$ & $80.80 \pm 3.61$ & $62.98 \pm 2.74$ & $89.72 \pm 1.72$ & $72.82 \pm 2.17$ & $94.33 \pm 1.51$ \\
    MAE & $43.57 \pm 2.62$ & $72.81 \pm 3.36$ & $55.00 \pm 2.48$ & $84.23 \pm 2.14$ & $66.82 \pm 2.46$ & $91.35 \pm 1.50$ \\
    iBOT & $53.64 \pm 4.14$ & $83.75 \pm 3.03$ & $64.94 \pm 2.83$ & $90.59 \pm 1.63$ & $75.78 \pm 2.44$ & $95.56 \pm 1.33$ \\
    MSN-G & $53.22 \pm 3.20$ & $82.26 \pm 3.08$ & $64.53 \pm 2.45$ & $89.89 \pm 1.91$ & $74.26 \pm 2.51$ & $94.68 \pm 1.49$ \\
    DINOv3 & $51.64 \pm 3.05$ & $81.06 \pm 2.99$ & $62.44 \pm 2.58$ & $89.22 \pm 2.11$ & $75.36 \pm 2.32$ & $94.92 \pm 1.67$ \\
    MSN-W & $55.59 \pm 2.94$ & $88.42 \pm 2.63$ & $61.51 \pm 2.12$ & $89.57 \pm 1.78$ & $68.43 \pm 1.98$ & $92.11 \pm 1.47$ \\
    MSN-GW & \bestresult{62.67}{3.65} & \bestresult{91.80}{2.19} & \bestresult{68.92}{2.27} & \bestresult{92.44}{1.55} & $72.16 \pm 2.05$ & $92.99 \pm 1.21$ \\
    MSN-GW800 & $58.69 \pm 4.65$ & $86.95 \pm 2.89$ & $67.38 \pm 2.74$ & $89.49 \pm 2.61$ & $69.18 \pm 2.49$ & $91.84 \pm 2.24$ \\
    Random & $9.03 \pm 1.10$ & $28.42 \pm 2.23$ & $11.38 \pm 1.12$ & $33.77 \pm 1.93$ & $16.22 \pm 1.51$ & $42.31 \pm 2.34$ \\
    \appendixmodelgroup{7}{ViT-B/16}
    MoCo~v3 & $53.41 \pm 3.04$ & $82.84 \pm 2.87$ & $65.53 \pm 2.20$ & $91.02 \pm 1.50$ & $75.33 \pm 1.93$ & $95.22 \pm 1.35$ \\
    MAE & $44.88 \pm 3.15$ & $72.20 \pm 2.74$ & $55.54 \pm 2.68$ & $83.01 \pm 2.67$ & $66.16 \pm 2.00$ & $90.93 \pm 1.50$ \\
    iBOT (1K teacher) & $53.26 \pm 3.16$ & $83.77 \pm 3.18$ & $64.87 \pm 2.12$ & $90.84 \pm 1.72$ & $75.40 \pm 2.77$ & \bestresult{95.67}{1.36} \\
    iBOT (22K student) & $48.42 \pm 3.35$ & $78.18 \pm 3.69$ & $59.56 \pm 2.33$ & $88.08 \pm 2.10$ & $74.22 \pm 1.99$ & $95.03 \pm 1.42$ \\
    MSN-G & $53.44 \pm 3.35$ & $81.51 \pm 3.28$ & $64.92 \pm 2.18$ & $89.50 \pm 1.53$ & $73.25 \pm 2.15$ & $94.52 \pm 1.52$ \\
    DINOv3 & $48.86 \pm 2.87$ & $78.05 \pm 3.28$ & $60.23 \pm 2.37$ & $87.69 \pm 1.88$ & $72.20 \pm 2.08$ & $93.52 \pm 1.09$ \\
    \appendixmodelgroup{7}{ViT-L/16}
    MAE & $50.48 \pm 3.10$ & $80.01 \pm 2.92$ & $62.15 \pm 2.45$ & $89.03 \pm 1.88$ & $72.54 \pm 2.64$ & $94.09 \pm 1.24$ \\
    iBOT (1K teacher) & $52.10 \pm 3.47$ & $83.82 \pm 2.46$ & $63.16 \pm 2.32$ & $90.87 \pm 1.77$ & \bestresult{75.95}{1.88} & $95.38 \pm 1.53$ \\
    iBOT (22K student) & $51.70 \pm 2.48$ & $81.16 \pm 2.51$ & $61.86 \pm 2.21$ & $89.40 \pm 1.73$ & $74.22 \pm 2.25$ & $94.27 \pm 1.40$ \\
    MSN-G & $55.32 \pm 3.65$ & $84.02 \pm 2.93$ & $66.75 \pm 2.45$ & $90.51 \pm 1.68$ & $74.40 \pm 2.09$ & $95.42 \pm 1.25$ \\
    DINOv3 & $41.54 \pm 2.91$ & $72.86 \pm 3.60$ & $51.77 \pm 2.46$ & $82.22 \pm 2.59$ & $62.99 \pm 2.48$ & $88.78 \pm 1.84$ \\
    \bottomrule
  \end{resulttabular}
  \appendixtablenote{Top-1 denotes Top-1 Balanced Accuracy. Hit@5 denotes Balanced Hit@5 (top five reference images). Values are means (\%) \(\pm\) sample standard deviations (percentage points) across the 30 splits. Within each split, we averaged the scores for seeds 0, 1, and 2 for Random, MSN-W, and MSN-GW and used one checkpoint for each other condition. Shaded cells show the highest mean in each column in bold.}
\end{appendixresulttable}

\begin{appendixresulttable}{\textbf{Family-level} identification on XDD using weighted \textit{k}-nearest neighbors for the taxa eligible at each shot count.}{tab:app-xdd-knn-main-family}
  \begin{resulttabular}{3}
    \toprule
    Model & 1-shot (7 families) & 2-shot (7 families) & 5-shot (6 families) \\
    \appendixmodelgroup{4}{ViT-S/16}
    MoCo~v3 & $79.06 \pm 2.37$ & $83.04 \pm 1.90$ & $89.26 \pm 1.98$ \\
    MAE & $72.88 \pm 1.83$ & $76.56 \pm 1.98$ & $82.41 \pm 2.45$ \\
    iBOT & $81.19 \pm 2.45$ & $84.61 \pm 1.65$ & $91.11 \pm 2.14$ \\
    MSN-G & $79.57 \pm 2.32$ & $83.05 \pm 1.49$ & $88.64 \pm 2.43$ \\
    DINOv3 & $81.15 \pm 1.70$ & $84.60 \pm 2.26$ & $91.70 \pm 2.22$ \\
    MSN-W & $83.23 \pm 1.64$ & $85.86 \pm 1.84$ & $88.39 \pm 1.83$ \\
    MSN-GW & \bestresult{86.06}{1.15} & \bestresult{88.52}{1.46} & $89.67 \pm 2.20$ \\
    MSN-GW800 & $82.05 \pm 1.85$ & $85.46 \pm 1.67$ & $86.28 \pm 2.80$ \\
    Random & $25.77 \pm 1.56$ & $27.48 \pm 1.46$ & $29.68 \pm 1.60$ \\
    \appendixmodelgroup{4}{ViT-B/16}
    MoCo~v3 & $80.61 \pm 2.13$ & $84.10 \pm 1.54$ & $90.42 \pm 1.88$ \\
    MAE & $73.95 \pm 2.47$ & $77.92 \pm 1.92$ & $82.47 \pm 2.13$ \\
    iBOT (1K teacher) & $80.70 \pm 2.34$ & $84.47 \pm 1.82$ & $90.74 \pm 2.54$ \\
    iBOT (22K student) & $77.66 \pm 2.50$ & $81.93 \pm 2.03$ & $89.94 \pm 2.16$ \\
    MSN-G & $80.39 \pm 2.47$ & $83.60 \pm 1.94$ & $88.72 \pm 2.20$ \\
    DINOv3 & $77.93 \pm 2.11$ & $82.51 \pm 1.79$ & $88.14 \pm 2.36$ \\
    \appendixmodelgroup{4}{ViT-L/16}
    MAE & $78.54 \pm 2.26$ & $82.94 \pm 2.24$ & $87.67 \pm 2.32$ \\
    iBOT (1K teacher) & $80.82 \pm 2.28$ & $84.42 \pm 1.50$ & \bestresult{91.72}{1.98} \\
    iBOT (22K student) & $80.12 \pm 2.14$ & $84.35 \pm 1.60$ & $91.13 \pm 1.64$ \\
    MSN-G & $81.73 \pm 2.13$ & $85.20 \pm 1.92$ & $90.41 \pm 2.19$ \\
    DINOv3 & $70.69 \pm 2.53$ & $76.05 \pm 2.12$ & $81.99 \pm 2.68$ \\
    \bottomrule
  \end{resulttabular}
  \appendixtablenote{The columns report Top-1 Balanced Accuracy. Values are means (\%) \(\pm\) sample standard deviations (percentage points) across the 30 splits. Within each split, we averaged the scores for seeds 0, 1, and 2 for Random, MSN-W, and MSN-GW and used one checkpoint for each other condition. Shaded cells show the highest mean in each column in bold.}
\end{appendixresulttable}

\subsection{Fixed cohort of 33 species-level taxa}
\label{app:xdd-fixed}
Each of these taxa had at least six trees. Within each split, we reserved five trees per taxon and used one reference image from each of the first one, two, or five trees in the same random ordering. All five trees were excluded from testing at every shot count, so the test images were identical within the split. At five shots, both cohorts used the same reference and test images.

\paragraph{Linear probing.}\leavevmode\par
Tables~\ref{tab:app-xdd-logistic-fixed-species}--\ref{tab:app-xdd-logistic-fixed-family} give the results as the number of reference trees increases for these 33 taxa.

\begin{appendixresulttable}{\textbf{Species-level} identification on XDD using linear probing for the same 33 species-level taxa at all shot counts.}{tab:app-xdd-logistic-fixed-species}
  \begin{resulttabular}{6}
    \toprule
    & \multicolumn{2}{c}{1-shot (33 taxa)} & \multicolumn{2}{c}{2-shot (33 taxa)} & \multicolumn{2}{c}{5-shot (33 taxa)} \\
    \cmidrule(lr){2-3}\cmidrule(lr){4-5}\cmidrule(l){6-7}
    Model & Top-1 & Top-5 & Top-1 & Top-5 & Top-1 & Top-5 \\
    \appendixmodelgroup{7}{ViT-S/16}
    MoCo~v3 & $41.19 \pm 2.91$ & $82.13 \pm 2.56$ & $50.37 \pm 2.59$ & $90.73 \pm 1.95$ & $62.94 \pm 2.47$ & $96.04 \pm 0.98$ \\
    MAE & $33.65 \pm 2.77$ & $75.86 \pm 3.44$ & $42.49 \pm 2.45$ & $85.09 \pm 2.36$ & $53.76 \pm 2.25$ & $92.80 \pm 1.40$ \\
    iBOT & $42.09 \pm 3.25$ & $84.35 \pm 2.96$ & $52.67 \pm 2.75$ & $91.96 \pm 1.91$ & \bestresult{64.93}{2.07} & $96.49 \pm 1.13$ \\
    MSN-G & $40.38 \pm 3.43$ & $81.38 \pm 2.69$ & $50.61 \pm 2.78$ & $90.21 \pm 1.63$ & $62.65 \pm 2.25$ & $95.77 \pm 1.14$ \\
    DINOv3 & $40.65 \pm 3.56$ & $81.05 \pm 2.57$ & $50.88 \pm 3.23$ & $89.45 \pm 1.87$ & $63.00 \pm 2.64$ & $95.02 \pm 1.06$ \\
    MSN-W & $39.64 \pm 3.14$ & $83.42 \pm 2.79$ & $48.57 \pm 2.58$ & $91.18 \pm 1.87$ & $61.87 \pm 2.35$ & $96.09 \pm 0.97$ \\
    MSN-GW & \bestresult{44.05}{3.41} & \bestresult{91.22}{2.37} & \bestresult{52.72}{1.79} & \bestresult{95.66}{1.32} & $63.30 \pm 1.86$ & \bestresult{97.63}{0.77} \\
    MSN-GW800 & $42.13 \pm 2.83$ & $87.41 \pm 2.79$ & $50.68 \pm 2.55$ & $93.49 \pm 1.67$ & $62.22 \pm 2.43$ & $97.02 \pm 0.98$ \\
    Random & $8.66 \pm 1.30$ & $31.65 \pm 2.63$ & $11.08 \pm 1.15$ & $37.26 \pm 1.85$ & $14.80 \pm 1.20$ & $45.39 \pm 1.43$ \\
    \appendixmodelgroup{7}{ViT-B/16}
    MoCo~v3 & $42.08 \pm 2.72$ & $83.87 \pm 2.53$ & $51.91 \pm 2.76$ & $91.32 \pm 1.72$ & $63.93 \pm 2.56$ & $96.12 \pm 0.93$ \\
    MAE & $35.82 \pm 3.25$ & $75.23 \pm 2.64$ & $45.62 \pm 2.79$ & $85.73 \pm 2.17$ & $58.21 \pm 2.43$ & $94.27 \pm 1.35$ \\
    iBOT (1K teacher) & $41.50 \pm 3.75$ & $83.52 \pm 2.68$ & $52.35 \pm 2.50$ & $91.82 \pm 1.94$ & $64.66 \pm 2.30$ & $96.47 \pm 1.25$ \\
    iBOT (22K student) & $39.20 \pm 3.36$ & $79.96 \pm 2.85$ & $50.66 \pm 3.32$ & $89.83 \pm 1.93$ & $62.74 \pm 2.23$ & $95.48 \pm 1.15$ \\
    MSN-G & $41.60 \pm 3.46$ & $82.25 \pm 2.96$ & $52.37 \pm 2.44$ & $91.13 \pm 1.71$ & $64.69 \pm 2.30$ & $96.03 \pm 0.94$ \\
    DINOv3 & $37.68 \pm 2.67$ & $77.19 \pm 2.80$ & $48.10 \pm 2.78$ & $86.62 \pm 1.75$ & $60.82 \pm 2.56$ & $94.05 \pm 0.97$ \\
    \appendixmodelgroup{7}{ViT-L/16}
    MAE & $40.45 \pm 3.12$ & $80.43 \pm 2.53$ & $49.97 \pm 2.96$ & $89.59 \pm 1.79$ & $61.72 \pm 2.43$ & $95.39 \pm 0.89$ \\
    iBOT (1K teacher) & $41.15 \pm 3.51$ & $83.77 \pm 2.49$ & $51.47 \pm 2.79$ & $91.73 \pm 1.81$ & $63.90 \pm 2.13$ & $96.15 \pm 1.26$ \\
    iBOT (22K student) & $38.32 \pm 3.18$ & $78.86 \pm 2.53$ & $49.26 \pm 2.93$ & $88.36 \pm 1.98$ & $61.91 \pm 1.85$ & $94.64 \pm 1.24$ \\
    MSN-G & $41.95 \pm 3.46$ & $83.36 \pm 2.96$ & $52.27 \pm 2.44$ & $91.86 \pm 1.58$ & $64.73 \pm 2.13$ & $96.65 \pm 1.02$ \\
    DINOv3 & $31.12 \pm 2.68$ & $70.64 \pm 2.90$ & $41.85 \pm 2.05$ & $81.78 \pm 2.13$ & $55.38 \pm 2.22$ & $91.53 \pm 1.66$ \\
    \bottomrule
  \end{resulttabular}
  \appendixtablenote{Top-1 and Top-5 denote Top-1 and Top-5 Balanced Accuracy. Within each split, the test images were identical at all three shot counts. Values are means (\%) \(\pm\) sample standard deviations (percentage points) across the 30 splits. Within each split, we averaged the scores for seeds 0, 1, and 2 for Random, MSN-W, and MSN-GW and used one checkpoint for each other condition. Shaded cells show the highest mean in each column in bold.}
\end{appendixresulttable}

\begin{appendixresulttable}{\textbf{Genus-level} identification on XDD using linear probing for the same 33 species-level taxa at all shot counts.}{tab:app-xdd-logistic-fixed-genus}
  \begin{resulttabular}{6}
    \toprule
    & \multicolumn{2}{c}{1-shot (18 genera)} & \multicolumn{2}{c}{2-shot (18 genera)} & \multicolumn{2}{c}{5-shot (18 genera)} \\
    \cmidrule(lr){2-3}\cmidrule(lr){4-5}\cmidrule(l){6-7}
    Model & Top-1 & Hit@5 & Top-1 & Hit@5 & Top-1 & Hit@5 \\
    \appendixmodelgroup{7}{ViT-S/16}
    MoCo~v3 & $57.38 \pm 4.31$ & $88.25 \pm 3.16$ & $67.96 \pm 3.81$ & $94.67 \pm 1.57$ & $79.77 \pm 2.32$ & $98.55 \pm 0.70$ \\
    MAE & $47.26 \pm 4.88$ & $83.17 \pm 4.36$ & $58.41 \pm 3.82$ & $91.05 \pm 2.71$ & $70.44 \pm 1.93$ & $96.34 \pm 1.11$ \\
    iBOT & $57.97 \pm 4.32$ & $90.36 \pm 2.69$ & $70.18 \pm 3.93$ & $96.07 \pm 1.49$ & $82.33 \pm 2.30$ & $98.91 \pm 0.63$ \\
    MSN-G & $56.26 \pm 4.78$ & $88.42 \pm 2.56$ & $68.33 \pm 4.25$ & $94.94 \pm 1.64$ & $80.38 \pm 2.39$ & $98.52 \pm 0.66$ \\
    DINOv3 & $57.68 \pm 4.82$ & $90.04 \pm 2.64$ & $69.28 \pm 3.59$ & $95.51 \pm 1.70$ & $81.05 \pm 2.33$ & $98.59 \pm 0.76$ \\
    MSN-W & $55.56 \pm 4.05$ & $89.45 \pm 3.45$ & $65.36 \pm 3.99$ & $94.76 \pm 1.47$ & $78.41 \pm 2.72$ & $97.93 \pm 1.07$ \\
    MSN-GW & \bestresult{61.78}{5.41} & \bestresult{94.42}{2.80} & \bestresult{70.57}{2.57} & \bestresult{97.33}{1.12} & $79.52 \pm 2.18$ & $98.45 \pm 0.87$ \\
    MSN-GW800 & $58.18 \pm 4.32$ & $88.92 \pm 3.21$ & $66.87 \pm 3.75$ & $94.18 \pm 2.32$ & $77.44 \pm 2.93$ & $97.62 \pm 1.19$ \\
    Random & $13.12 \pm 1.77$ & $39.98 \pm 3.39$ & $16.20 \pm 1.55$ & $45.42 \pm 2.68$ & $20.37 \pm 1.29$ & $52.54 \pm 2.01$ \\
    \appendixmodelgroup{7}{ViT-B/16}
    MoCo~v3 & $59.31 \pm 3.92$ & $90.21 \pm 2.66$ & $69.79 \pm 4.18$ & $95.63 \pm 1.34$ & $81.48 \pm 2.58$ & $98.78 \pm 0.66$ \\
    MAE & $49.24 \pm 4.76$ & $81.72 \pm 4.08$ & $61.01 \pm 3.57$ & $90.55 \pm 2.18$ & $74.78 \pm 2.45$ & $96.91 \pm 0.83$ \\
    iBOT (1K teacher) & $57.52 \pm 4.41$ & $90.78 \pm 2.34$ & $69.72 \pm 4.02$ & $96.29 \pm 1.38$ & $81.78 \pm 2.44$ & \bestresult{99.03}{0.52} \\
    iBOT (22K student) & $55.51 \pm 4.00$ & $88.15 \pm 2.85$ & $69.03 \pm 3.74$ & $95.04 \pm 1.53$ & $81.40 \pm 2.23$ & $98.34 \pm 0.94$ \\
    MSN-G & $56.81 \pm 4.52$ & $88.94 \pm 2.93$ & $69.74 \pm 4.06$ & $95.28 \pm 1.59$ & $81.42 \pm 2.81$ & $98.58 \pm 0.71$ \\
    DINOv3 & $53.85 \pm 3.64$ & $86.61 \pm 2.96$ & $66.58 \pm 3.30$ & $93.83 \pm 1.59$ & $79.22 \pm 2.39$ & $98.06 \pm 0.72$ \\
    \appendixmodelgroup{7}{ViT-L/16}
    MAE & $56.24 \pm 4.11$ & $87.98 \pm 2.81$ & $66.76 \pm 3.57$ & $94.66 \pm 1.70$ & $78.09 \pm 2.31$ & $98.23 \pm 0.74$ \\
    iBOT (1K teacher) & $57.40 \pm 4.75$ & $90.65 \pm 2.42$ & $69.51 \pm 3.76$ & $96.18 \pm 1.60$ & $81.88 \pm 2.39$ & $98.66 \pm 0.80$ \\
    iBOT (22K student) & $55.43 \pm 3.90$ & $88.25 \pm 2.71$ & $68.79 \pm 4.03$ & $94.90 \pm 1.63$ & $81.63 \pm 2.18$ & $98.46 \pm 0.82$ \\
    MSN-G & $58.26 \pm 4.32$ & $90.57 \pm 2.74$ & $70.35 \pm 3.94$ & $96.05 \pm 1.20$ & \bestresult{82.39}{2.23} & $98.99 \pm 0.49$ \\
    DINOv3 & $45.04 \pm 3.39$ & $81.03 \pm 3.13$ & $59.06 \pm 2.66$ & $89.86 \pm 2.13$ & $73.94 \pm 2.06$ & $96.73 \pm 0.96$ \\
    \bottomrule
  \end{resulttabular}
  \appendixtablenote{Top-1 denotes Top-1 Balanced Accuracy. Hit@5 denotes Genus-level Balanced Hit@5 (top five predicted species-level taxa). Within each split, the test images were identical at all three shot counts. Values are means (\%) \(\pm\) sample standard deviations (percentage points) across the 30 splits. Within each split, we averaged the scores for seeds 0, 1, and 2 for Random, MSN-W, and MSN-GW and used one checkpoint for each other condition. Shaded cells show the highest mean in each column in bold.}
\end{appendixresulttable}

\begin{appendixresulttable}{\textbf{Family-level} identification on XDD using linear probing for the same 33 species-level taxa at all shot counts.}{tab:app-xdd-logistic-fixed-family}
  \begin{resulttabular}{3}
    \toprule
    Model & 1-shot (6 families) & 2-shot (6 families) & 5-shot (6 families) \\
    \appendixmodelgroup{4}{ViT-S/16}
    MoCo~v3 & $78.57 \pm 3.69$ & $85.56 \pm 3.28$ & $92.04 \pm 1.76$ \\
    MAE & $64.50 \pm 4.69$ & $74.45 \pm 3.12$ & $83.72 \pm 1.90$ \\
    iBOT & $78.45 \pm 3.47$ & $87.17 \pm 3.32$ & $93.54 \pm 2.13$ \\
    MSN-G & $76.29 \pm 4.22$ & $85.14 \pm 3.03$ & $91.18 \pm 1.89$ \\
    DINOv3 & $79.58 \pm 3.50$ & $88.18 \pm 2.76$ & $93.82 \pm 2.06$ \\
    MSN-W & $80.76 \pm 2.81$ & $86.56 \pm 2.85$ & $92.11 \pm 1.63$ \\
    MSN-GW & \bestresult{85.06}{2.29} & \bestresult{88.93}{2.15} & $92.26 \pm 1.57$ \\
    MSN-GW800 & $81.01 \pm 2.22$ & $85.42 \pm 2.22$ & $89.73 \pm 2.53$ \\
    Random & $26.51 \pm 2.17$ & $30.55 \pm 2.05$ & $35.33 \pm 1.72$ \\
    \appendixmodelgroup{4}{ViT-B/16}
    MoCo~v3 & $79.54 \pm 3.34$ & $86.84 \pm 2.87$ & $92.84 \pm 1.98$ \\
    MAE & $68.94 \pm 3.62$ & $78.36 \pm 3.24$ & $88.25 \pm 2.23$ \\
    iBOT (1K teacher) & $78.37 \pm 3.49$ & $87.53 \pm 3.36$ & $93.08 \pm 2.28$ \\
    iBOT (22K student) & $76.15 \pm 3.55$ & $86.18 \pm 3.53$ & $93.17 \pm 2.10$ \\
    MSN-G & $78.10 \pm 3.12$ & $86.73 \pm 3.01$ & $92.15 \pm 2.19$ \\
    DINOv3 & $74.94 \pm 3.34$ & $85.28 \pm 3.11$ & $91.74 \pm 2.23$ \\
    \appendixmodelgroup{4}{ViT-L/16}
    MAE & $76.44 \pm 3.63$ & $84.21 \pm 3.01$ & $90.40 \pm 1.83$ \\
    iBOT (1K teacher) & $78.06 \pm 4.40$ & $87.25 \pm 2.51$ & $93.65 \pm 2.31$ \\
    iBOT (22K student) & $78.55 \pm 3.19$ & $87.81 \pm 2.39$ & \bestresult{94.10}{1.91} \\
    MSN-G & $79.89 \pm 3.17$ & $88.02 \pm 2.66$ & $93.35 \pm 1.74$ \\
    DINOv3 & $65.01 \pm 3.85$ & $78.68 \pm 3.00$ & $89.41 \pm 1.78$ \\
    \bottomrule
  \end{resulttabular}
  \appendixtablenote{The columns report Top-1 Balanced Accuracy. Within each split, the test images were identical at all three shot counts. Values are means (\%) \(\pm\) sample standard deviations (percentage points) across the 30 splits. Within each split, we averaged the scores for seeds 0, 1, and 2 for Random, MSN-W, and MSN-GW and used one checkpoint for each other condition. Shaded cells show the highest mean in each column in bold.}
\end{appendixresulttable}

\paragraph{Weighted \(k\)-nearest neighbors.}\leavevmode\par
Tables~\ref{tab:app-xdd-knn-fixed-species}--\ref{tab:app-xdd-knn-fixed-family} give the nearest-neighbor results on the same fixed cohort.

\begin{appendixresulttable}{\textbf{Species-level} identification on XDD using weighted \textit{k}-nearest neighbors for the same 33 species-level taxa at all shot counts.}{tab:app-xdd-knn-fixed-species}
  \begin{resulttabular}{6}
    \toprule
    & \multicolumn{2}{c}{1-shot (33 taxa)} & \multicolumn{2}{c}{2-shot (33 taxa)} & \multicolumn{2}{c}{5-shot (33 taxa)} \\
    \cmidrule(lr){2-3}\cmidrule(lr){4-5}\cmidrule(l){6-7}
    Model & Top-1 & Hit@5 & Top-1 & Hit@5 & Top-1 & Hit@5 \\
    \appendixmodelgroup{7}{ViT-S/16}
    MoCo~v3 & $39.86 \pm 3.17$ & $81.15 \pm 2.83$ & $46.66 \pm 2.71$ & $85.33 \pm 2.63$ & $54.68 \pm 2.14$ & $88.56 \pm 1.60$ \\
    MAE & $34.35 \pm 2.77$ & $71.89 \pm 3.35$ & $40.23 \pm 2.13$ & $77.76 \pm 2.48$ & $49.04 \pm 2.59$ & $82.96 \pm 1.80$ \\
    iBOT & $41.16 \pm 3.29$ & $84.32 \pm 3.25$ & \bestresult{48.53}{2.42} & $87.19 \pm 2.39$ & \bestresult{57.37}{1.80} & $89.63 \pm 1.78$ \\
    MSN-G & $39.09 \pm 3.34$ & $80.68 \pm 3.16$ & $46.57 \pm 2.31$ & $85.08 \pm 1.98$ & $56.12 \pm 2.04$ & $88.77 \pm 1.69$ \\
    DINOv3 & $39.50 \pm 3.32$ & $80.32 \pm 2.48$ & $46.27 \pm 2.38$ & $84.59 \pm 2.00$ & $56.06 \pm 2.21$ & $88.16 \pm 1.48$ \\
    MSN-W & $37.31 \pm 2.89$ & $82.51 \pm 2.93$ & $42.93 \pm 2.13$ & $82.37 \pm 2.42$ & $49.17 \pm 1.81$ & $85.35 \pm 1.54$ \\
    MSN-GW & \bestresult{42.06}{3.34} & \bestresult{90.69}{2.64} & $48.19 \pm 2.28$ & \bestresult{87.80}{2.00} & $53.33 \pm 1.37$ & $88.43 \pm 1.25$ \\
    MSN-GW800 & $40.57 \pm 3.14$ & $87.46 \pm 2.75$ & $46.71 \pm 3.11$ & $85.74 \pm 2.57$ & $52.03 \pm 2.25$ & $87.22 \pm 2.04$ \\
    Random & $7.73 \pm 1.26$ & $29.16 \pm 2.74$ & $8.97 \pm 1.29$ & $30.67 \pm 2.06$ & $10.97 \pm 1.01$ & $33.73 \pm 1.54$ \\
    \appendixmodelgroup{7}{ViT-B/16}
    MoCo~v3 & $41.12 \pm 2.57$ & $83.28 \pm 2.78$ & $47.65 \pm 2.77$ & $86.74 \pm 2.36$ & $56.33 \pm 1.98$ & $89.09 \pm 1.63$ \\
    MAE & $33.60 \pm 3.90$ & $70.31 \pm 3.47$ & $40.53 \pm 2.48$ & $78.25 \pm 2.39$ & $49.73 \pm 1.85$ & $84.29 \pm 1.80$ \\
    iBOT (1K teacher) & $40.50 \pm 3.81$ & $83.15 \pm 3.11$ & $47.54 \pm 2.12$ & $86.73 \pm 2.24$ & $57.34 \pm 2.06$ & \bestresult{89.70}{1.72} \\
    iBOT (22K student) & $37.67 \pm 3.29$ & $78.40 \pm 2.62$ & $45.37 \pm 3.13$ & $83.87 \pm 2.33$ & $54.83 \pm 1.94$ & $87.79 \pm 1.58$ \\
    MSN-G & $40.60 \pm 3.26$ & $81.20 \pm 3.29$ & $48.05 \pm 2.10$ & $85.98 \pm 2.24$ & $56.17 \pm 1.72$ & $89.01 \pm 1.47$ \\
    DINOv3 & $36.09 \pm 2.55$ & $75.80 \pm 2.93$ & $42.51 \pm 2.62$ & $80.99 \pm 1.78$ & $52.26 \pm 2.18$ & $85.48 \pm 1.99$ \\
    \appendixmodelgroup{7}{ViT-L/16}
    MAE & $38.62 \pm 3.46$ & $76.74 \pm 2.60$ & $46.19 \pm 2.65$ & $82.33 \pm 2.29$ & $55.35 \pm 2.11$ & $87.69 \pm 1.30$ \\
    iBOT (1K teacher) & $40.02 \pm 3.59$ & $83.34 \pm 2.88$ & $46.89 \pm 2.56$ & $86.62 \pm 2.43$ & $56.91 \pm 2.04$ & $88.87 \pm 1.44$ \\
    iBOT (22K student) & $37.07 \pm 2.96$ & $77.65 \pm 3.19$ & $44.19 \pm 2.60$ & $82.58 \pm 2.73$ & $54.18 \pm 1.96$ & $86.89 \pm 1.55$ \\
    MSN-G & $40.98 \pm 3.65$ & $81.99 \pm 3.16$ & $47.89 \pm 2.95$ & $86.46 \pm 2.14$ & $56.07 \pm 1.85$ & $89.32 \pm 1.61$ \\
    DINOv3 & $29.33 \pm 3.03$ & $67.68 \pm 3.13$ & $35.82 \pm 2.22$ & $73.60 \pm 2.41$ & $44.97 \pm 1.94$ & $79.33 \pm 2.01$ \\
    \bottomrule
  \end{resulttabular}
  \appendixtablenote{Top-1 denotes Top-1 Balanced Accuracy. Hit@5 denotes Balanced Hit@5 (top five reference images). Within each split, the test images were identical at all three shot counts. Values are means (\%) \(\pm\) sample standard deviations (percentage points) across the 30 splits. Within each split, we averaged the scores for seeds 0, 1, and 2 for Random, MSN-W, and MSN-GW and used one checkpoint for each other condition. Shaded cells show the highest mean in each column in bold.}
\end{appendixresulttable}

\begin{appendixresulttable}{\textbf{Genus-level} identification on XDD using weighted \textit{k}-nearest neighbors for the same 33 species-level taxa at all shot counts.}{tab:app-xdd-knn-fixed-genus}
  \begin{resulttabular}{6}
    \toprule
    & \multicolumn{2}{c}{1-shot (18 genera)} & \multicolumn{2}{c}{2-shot (18 genera)} & \multicolumn{2}{c}{5-shot (18 genera)} \\
    \cmidrule(lr){2-3}\cmidrule(lr){4-5}\cmidrule(l){6-7}
    Model & Top-1 & Hit@5 & Top-1 & Hit@5 & Top-1 & Hit@5 \\
    \appendixmodelgroup{7}{ViT-S/16}
    MoCo~v3 & $55.79 \pm 4.52$ & $87.30 \pm 3.14$ & $64.14 \pm 3.63$ & $91.96 \pm 1.91$ & $72.82 \pm 2.17$ & $94.33 \pm 1.51$ \\
    MAE & $48.91 \pm 3.90$ & $81.76 \pm 3.53$ & $56.29 \pm 3.15$ & $86.87 \pm 2.54$ & $66.82 \pm 2.46$ & $91.35 \pm 1.50$ \\
    iBOT & $57.16 \pm 4.71$ & $90.06 \pm 2.98$ & $65.66 \pm 4.08$ & \bestresult{93.75}{2.19} & $75.78 \pm 2.44$ & $95.56 \pm 1.33$ \\
    MSN-G & $54.68 \pm 4.73$ & $87.16 \pm 3.14$ & $63.79 \pm 3.87$ & $92.00 \pm 2.41$ & $74.26 \pm 2.51$ & $94.68 \pm 1.49$ \\
    DINOv3 & $56.01 \pm 4.48$ & $88.89 \pm 2.68$ & $64.24 \pm 3.61$ & $92.18 \pm 2.40$ & $75.36 \pm 2.32$ & $94.92 \pm 1.67$ \\
    MSN-W & $53.62 \pm 3.91$ & $89.87 \pm 3.79$ & $60.68 \pm 3.07$ & $89.66 \pm 2.52$ & $68.43 \pm 1.98$ & $92.11 \pm 1.47$ \\
    MSN-GW & \bestresult{59.76}{5.24} & \bestresult{93.52}{3.13} & \bestresult{67.15}{2.49} & $92.13 \pm 2.05$ & $72.16 \pm 2.05$ & $92.99 \pm 1.21$ \\
    MSN-GW800 & $57.05 \pm 4.34$ & $88.14 \pm 3.30$ & $64.20 \pm 3.74$ & $88.56 \pm 3.84$ & $69.18 \pm 2.49$ & $91.84 \pm 2.24$ \\
    Random & $11.98 \pm 1.80$ & $37.35 \pm 3.58$ & $13.60 \pm 1.45$ & $39.22 \pm 3.16$ & $16.22 \pm 1.51$ & $42.31 \pm 2.34$ \\
    \appendixmodelgroup{7}{ViT-B/16}
    MoCo~v3 & $58.29 \pm 3.89$ & $89.58 \pm 3.00$ & $65.80 \pm 4.01$ & $93.34 \pm 1.73$ & $75.33 \pm 1.93$ & $95.22 \pm 1.35$ \\
    MAE & $46.64 \pm 5.68$ & $76.27 \pm 4.90$ & $55.33 \pm 3.42$ & $85.02 \pm 2.58$ & $66.16 \pm 2.00$ & $90.93 \pm 1.50$ \\
    iBOT (1K teacher) & $56.49 \pm 4.60$ & $89.96 \pm 2.87$ & $64.55 \pm 3.45$ & $93.57 \pm 1.99$ & $75.40 \pm 2.77$ & \bestresult{95.67}{1.36} \\
    iBOT (22K student) & $53.62 \pm 4.12$ & $86.36 \pm 2.98$ & $63.39 \pm 3.44$ & $91.77 \pm 2.17$ & $74.22 \pm 1.99$ & $95.03 \pm 1.42$ \\
    MSN-G & $55.59 \pm 4.66$ & $87.60 \pm 3.40$ & $64.72 \pm 3.30$ & $92.00 \pm 2.17$ & $73.25 \pm 2.15$ & $94.52 \pm 1.52$ \\
    DINOv3 & $51.89 \pm 3.66$ & $84.90 \pm 3.59$ & $60.81 \pm 3.18$ & $89.71 \pm 1.80$ & $72.20 \pm 2.08$ & $93.52 \pm 1.09$ \\
    \appendixmodelgroup{7}{ViT-L/16}
    MAE & $53.73 \pm 4.62$ & $83.93 \pm 3.78$ & $63.04 \pm 3.08$ & $89.82 \pm 2.26$ & $72.54 \pm 2.64$ & $94.09 \pm 1.24$ \\
    iBOT (1K teacher) & $56.07 \pm 4.61$ & $90.16 \pm 2.52$ & $64.46 \pm 3.77$ & $93.20 \pm 2.53$ & \bestresult{75.95}{1.88} & $95.38 \pm 1.53$ \\
    iBOT (22K student) & $53.93 \pm 3.75$ & $86.45 \pm 3.12$ & $62.69 \pm 3.67$ & $91.41 \pm 2.43$ & $74.22 \pm 2.25$ & $94.27 \pm 1.40$ \\
    MSN-G & $57.28 \pm 4.67$ & $89.00 \pm 2.97$ & $65.75 \pm 3.89$ & $93.01 \pm 1.98$ & $74.40 \pm 2.09$ & $95.42 \pm 1.25$ \\
    DINOv3 & $42.49 \pm 3.80$ & $77.85 \pm 3.67$ & $51.69 \pm 3.01$ & $83.39 \pm 2.61$ & $62.99 \pm 2.48$ & $88.78 \pm 1.84$ \\
    \bottomrule
  \end{resulttabular}
  \appendixtablenote{Top-1 denotes Top-1 Balanced Accuracy. Hit@5 denotes Balanced Hit@5 (top five reference images). Within each split, the test images were identical at all three shot counts. Values are means (\%) \(\pm\) sample standard deviations (percentage points) across the 30 splits. Within each split, we averaged the scores for seeds 0, 1, and 2 for Random, MSN-W, and MSN-GW and used one checkpoint for each other condition. Shaded cells show the highest mean in each column in bold.}
\end{appendixresulttable}

\begin{appendixresulttable}{\textbf{Family-level} identification on XDD using weighted \textit{k}-nearest neighbors for the same 33 species-level taxa at all shot counts.}{tab:app-xdd-knn-fixed-family}
  \begin{resulttabular}{3}
    \toprule
    Model & 1-shot (6 families) & 2-shot (6 families) & 5-shot (6 families) \\
    \appendixmodelgroup{4}{ViT-S/16}
    MoCo~v3 & $77.53 \pm 4.07$ & $83.67 \pm 2.93$ & $89.26 \pm 1.98$ \\
    MAE & $67.86 \pm 4.00$ & $74.78 \pm 3.85$ & $82.41 \pm 2.45$ \\
    iBOT & $78.20 \pm 3.64$ & $85.18 \pm 2.36$ & $91.11 \pm 2.14$ \\
    MSN-G & $75.55 \pm 4.34$ & $82.67 \pm 3.09$ & $88.64 \pm 2.43$ \\
    DINOv3 & $78.76 \pm 3.55$ & $85.33 \pm 2.97$ & $91.70 \pm 2.22$ \\
    MSN-W & $80.03 \pm 2.93$ & $84.50 \pm 2.78$ & $88.39 \pm 1.83$ \\
    MSN-GW & \bestresult{84.38}{2.43} & \bestresult{87.78}{2.12} & $89.67 \pm 2.20$ \\
    MSN-GW800 & $80.90 \pm 2.46$ & $84.92 \pm 2.24$ & $86.28 \pm 2.80$ \\
    Random & $24.80 \pm 2.12$ & $27.34 \pm 1.74$ & $29.68 \pm 1.60$ \\
    \appendixmodelgroup{4}{ViT-B/16}
    MoCo~v3 & $79.43 \pm 3.44$ & $85.29 \pm 2.54$ & $90.42 \pm 1.88$ \\
    MAE & $67.13 \pm 5.57$ & $74.93 \pm 3.37$ & $82.47 \pm 2.13$ \\
    iBOT (1K teacher) & $78.21 \pm 3.64$ & $84.74 \pm 2.70$ & $90.74 \pm 2.54$ \\
    iBOT (22K student) & $75.03 \pm 4.00$ & $82.75 \pm 2.74$ & $89.94 \pm 2.16$ \\
    MSN-G & $77.07 \pm 3.49$ & $84.43 \pm 2.51$ & $88.72 \pm 2.20$ \\
    DINOv3 & $73.63 \pm 3.40$ & $80.98 \pm 3.23$ & $88.14 \pm 2.36$ \\
    \appendixmodelgroup{4}{ViT-L/16}
    MAE & $74.13 \pm 4.39$ & $81.97 \pm 3.63$ & $87.67 \pm 2.32$ \\
    iBOT (1K teacher) & $77.39 \pm 4.51$ & $84.21 \pm 2.20$ & \bestresult{91.72}{1.98} \\
    iBOT (22K student) & $77.77 \pm 3.44$ & $84.38 \pm 1.91$ & $91.13 \pm 1.64$ \\
    MSN-G & $79.71 \pm 3.68$ & $85.84 \pm 2.87$ & $90.41 \pm 2.19$ \\
    DINOv3 & $62.71 \pm 3.82$ & $72.13 \pm 3.17$ & $81.99 \pm 2.68$ \\
    \bottomrule
  \end{resulttabular}
  \appendixtablenote{The columns report Top-1 Balanced Accuracy. Within each split, the test images were identical at all three shot counts. Values are means (\%) \(\pm\) sample standard deviations (percentage points) across the 30 splits. Within each split, we averaged the scores for seeds 0, 1, and 2 for Random, MSN-W, and MSN-GW and used one checkpoint for each other condition. Shaded cells show the highest mean in each column in bold.}
\end{appendixresulttable}

\clearpage
\section{Cross-magnification specimen retrieval on ArchiWood}
\label{app:archiwood}

\subsection{Overall and plane-specific accuracy}
\label{app:archiwood-overall}

For each ordered pair of magnifications within each anatomical plane, each of the 110 specimens served once as a query at the first magnification. We ranked all 110 candidate specimens at the second magnification and recorded whether the specimen with the same accession number ranked first or among the top five. Each of the six ordered magnification pairs contributed equally to the plane mean. All 18 directions contributed equally to the overall mean.

Across all 20 encoder conditions, MSN-W (ViT-S/16) had the highest overall Top-1 Accuracy (30.54\%) and Top-5 Accuracy (54.95\%) (Table~\ref{tab:app-archiwood-overall}). Among the general-purpose encoders, MSN-G achieved the highest Top-1 Accuracy (15.91\%) and the iBOT ImageNet-1K teacher achieved the highest Top-5 Accuracy (34.44\%), both with ViT-B/16.

\begin{appendixresulttable}{ArchiWood cross-magnification specimen retrieval across all 18 directions. Top-1 and Top-5 Accuracy are reported in percent.}{tab:app-archiwood-overall}
  \begin{resulttabular}{2}
    \toprule
    Method & Top-1 & Top-5 \\
    \appendixmodelgroup{3}{ViT-S/16}
    MoCo~v3 & $13.23$ & $32.37$ \\
    MAE & $12.83$ & $30.96$ \\
    iBOT & $13.64$ & $31.21$ \\
    MSN-G & $14.04$ & $32.47$ \\
    DINOv3 & $13.33$ & $31.21$ \\
    MSN-W & $30.54 \pm 0.81$ & \bestresult{54.95}{1.36} \\
    MSN-GW & $28.11 \pm 2.32$ & $50.49 \pm 2.09$ \\
    MSN-GW800 & $21.62$ & $40.10$ \\
    Random & $5.94 \pm 0.41$ & $20.67 \pm 0.56$ \\
    \appendixmodelgroup{3}{ViT-B/16}
    MoCo~v3 & $14.04$ & $33.43$ \\
    MAE & $12.83$ & $32.02$ \\
    iBOT (1K teacher) & $15.81$ & $34.44$ \\
    iBOT (22K student) & $13.08$ & $29.19$ \\
    MSN-G & $15.91$ & $33.54$ \\
    DINOv3 & $14.04$ & $33.08$ \\
    \appendixmodelgroup{3}{ViT-L/16}
    MAE & $13.13$ & $31.82$ \\
    iBOT (1K teacher) & $14.90$ & $34.29$ \\
    iBOT (22K student) & $11.82$ & $28.13$ \\
    MSN-G & $15.56$ & $32.73$ \\
    DINOv3 & $11.62$ & $27.27$ \\
    \appendixmodelgroup{3}{Local feature matching}
    SIFT + RANSAC & \bestresult{39.22}{} & $43.54$ \\
    \bottomrule
  \end{resulttabular}
  \appendixtablenote{Each score weights the 18 directions equally. In every direction, each of the 110 specimens serves once as the query against 110 candidate specimens. Blue shading and bold type mark the highest reported value in each column, including ties. For Random, MSN-W, and MSN-GW, values are the mean $\pm$ sample standard deviation across three seeds. The other encoders use one checkpoint each. SIFT + RANSAC uses no checkpoint. The iBOT labels 1K and 22K refer to ImageNet-1K and ImageNet-22K, respectively.}
\end{appendixresulttable}

The ranking varied by plane. MSN-W achieved the highest mean Top-5 Accuracy in the transverse (63.43\%) and tangential (61.97\%) planes. In the radial plane, the iBOT ImageNet-1K teacher (ViT-B/16) achieved 42.42\%, compared with 39.44\% for MSN-W (Table~\ref{tab:app-archiwood-planes}).

\begin{appendixresulttable}{ArchiWood \textbf{Top-1} and \textbf{Top-5} Accuracy (\%) for cross-magnification specimen retrieval in the \textbf{Transverse~plane}, \textbf{Radial~plane}, and \textbf{Tangential~plane}.}{tab:app-archiwood-planes}
  \begin{resulttabular}{6}
    \toprule
    & \multicolumn{2}{c}{\textbf{Transverse}} & \multicolumn{2}{c}{\textbf{Radial}} & \multicolumn{2}{c}{\textbf{Tangential}} \\
    \cmidrule(lr){2-3}\cmidrule(lr){4-5}\cmidrule(l){6-7}
    Method & \textbf{Top-1} & \textbf{Top-5} & \textbf{Top-1} & \textbf{Top-5} & \textbf{Top-1} & \textbf{Top-5} \\
    \appendixmodelgroup{7}{ViT-S/16}
    MoCo~v3 & $12.27$ & $31.06$ & $17.42$ & $35.91$ & $10.00$ & $30.15$ \\
    MAE & $14.39$ & $33.33$ & $11.97$ & $30.00$ & $12.12$ & $29.55$ \\
    iBOT & $10.30$ & $26.97$ & $16.97$ & $36.52$ & $13.64$ & $30.15$ \\
    MSN-G & $11.36$ & $27.88$ & $18.48$ & $38.33$ & $12.27$ & $31.21$ \\
    DINOv3 & $12.73$ & $31.82$ & $13.94$ & $31.06$ & $13.33$ & $30.76$ \\
    MSN-W & $37.98 \pm 3.63$ & \bestresult{63.43}{3.24} & $18.03 \pm 2.33$ & $39.44 \pm 1.62$ & $35.61 \pm 1.49$ & \bestresult{61.97}{2.33} \\
    MSN-GW & $30.25 \pm 1.98$ & $56.06 \pm 2.59$ & $18.03 \pm 1.09$ & $35.66 \pm 1.55$ & \bestresult{36.06}{4.46} & $59.75 \pm 2.94$ \\
    MSN-GW800 & $24.55$ & $44.55$ & $14.24$ & $32.12$ & $26.06$ & $43.64$ \\
    Random & $6.36 \pm 0.66$ & $23.28 \pm 0.17$ & $5.76 \pm 0.26$ & $19.49 \pm 0.91$ & $5.71 \pm 0.49$ & $19.24 \pm 0.61$ \\
    \appendixmodelgroup{7}{ViT-B/16}
    MoCo~v3 & $12.88$ & $32.73$ & $17.58$ & $38.03$ & $11.67$ & $29.55$ \\
    MAE & $12.58$ & $32.58$ & $16.52$ & $36.97$ & $9.39$ & $26.52$ \\
    iBOT (1K teacher) & $14.39$ & $30.15$ & $20.30$ & \bestresult{42.42}{} & $12.73$ & $30.76$ \\
    iBOT (22K student) & $10.61$ & $23.33$ & $15.30$ & $34.55$ & $13.33$ & $29.70$ \\
    MSN-G & $13.64$ & $30.45$ & $18.94$ & $37.58$ & $15.15$ & $32.58$ \\
    DINOv3 & $15.30$ & $35.45$ & $13.94$ & $31.97$ & $12.88$ & $31.82$ \\
    \appendixmodelgroup{7}{ViT-L/16}
    MAE & $12.73$ & $31.21$ & $16.21$ & $35.00$ & $10.45$ & $29.24$ \\
    iBOT (1K teacher) & $11.97$ & $31.06$ & $19.70$ & $40.76$ & $13.03$ & $31.06$ \\
    iBOT (22K student) & $11.67$ & $25.00$ & $10.76$ & $29.85$ & $13.03$ & $29.55$ \\
    MSN-G & $15.15$ & $29.55$ & $18.79$ & $39.24$ & $12.73$ & $29.39$ \\
    DINOv3 & $14.39$ & $30.61$ & $9.24$ & $22.42$ & $11.21$ & $28.79$ \\
    \appendixmodelgroup{7}{Local feature matching}
    SIFT + RANSAC & \bestresult{48.27}{} & $52.02$ & \bestresult{38.01}{} & $42.15$ & $31.38$ & $36.45$ \\
    \bottomrule
  \end{resulttabular}
  \appendixtablenote{Each score weights the six directions within the plane equally, with 110 candidate specimens per query. Blue shading and bold type mark the highest reported value in each column, including ties. For Random, MSN-W, and MSN-GW, values are the mean $\pm$ sample standard deviation across three seeds. The other encoders use one checkpoint each. SIFT + RANSAC uses no checkpoint.}
\end{appendixresulttable}

\subsection{Retrieval by magnification direction}
\label{app:archiwood-directions}

The arrows in Tables~\ref{tab:app-archiwood-transverse-top1}--\ref{tab:app-archiwood-tangential-top5} run from the query magnification to the candidate magnification. For example, in the transverse plane MSN-W retrieved the correct specimen at rank one for 50.30\% of queries from \(40\times\) to \(100\times\), and for 53.33\% in the reverse direction. Each pair of tables gives Top-1 Accuracy followed by Top-5 Accuracy, first for the transverse plane, then for the radial and tangential planes.

\begin{appendixresulttable}{ArchiWood \textbf{Top-1} Accuracy (\%) for cross-magnification specimen retrieval in the \textbf{Transverse plane}.}{tab:app-archiwood-transverse-top1}
  \begin{resulttabular}{6}
    \toprule
    Method & $40\!\to\!100$ & $40\!\to\!200$ & $100\!\to\!40$ & $100\!\to\!200$ & $200\!\to\!40$ & $200\!\to\!100$ \\
    \appendixmodelgroup{7}{ViT-S/16}
    MoCo~v3 & $16.36$ & $3.64$ & $13.64$ & $17.27$ & $1.82$ & $20.91$ \\
    MAE & $16.36$ & $2.73$ & $19.09$ & $24.55$ & $4.55$ & $19.09$ \\
    iBOT & $9.09$ & $1.82$ & $8.18$ & $20.00$ & $0.91$ & $21.82$ \\
    MSN-G & $7.27$ & $1.82$ & $4.55$ & $24.55$ & $1.82$ & $28.18$ \\
    DINOv3 & $11.82$ & $3.64$ & $13.64$ & $21.82$ & $0.91$ & $24.55$ \\
    MSN-W & $50.30 \pm 7.73$ & $13.94 \pm 1.05$ & $53.33 \pm 6.05$ & \bestresult{48.79}{4.30} & $12.42 \pm 3.19$ & \bestresult{49.09}{3.96} \\
    MSN-GW & $40.91 \pm 4.81$ & $11.21 \pm 2.92$ & $36.97 \pm 5.17$ & $41.21 \pm 3.67$ & $8.79 \pm 1.89$ & $42.42 \pm 9.55$ \\
    MSN-GW800 & $30.91$ & $10.00$ & $27.27$ & $34.55$ & $12.73$ & $31.82$ \\
    Random & $6.67 \pm 0.52$ & $4.24 \pm 0.52$ & $8.79 \pm 1.05$ & $8.18 \pm 0.00$ & $2.73 \pm 1.82$ & $7.58 \pm 1.39$ \\
    \appendixmodelgroup{7}{ViT-B/16}
    MoCo~v3 & $11.82$ & $2.73$ & $12.73$ & $20.91$ & $1.82$ & $27.27$ \\
    MAE & $19.09$ & $3.64$ & $14.55$ & $18.18$ & $4.55$ & $15.45$ \\
    iBOT (1K teacher) & $12.73$ & $1.82$ & $10.00$ & $30.91$ & $2.73$ & $28.18$ \\
    iBOT (22K student) & $7.27$ & $1.82$ & $5.45$ & $25.45$ & $1.82$ & $21.82$ \\
    MSN-G & $10.00$ & $0.00$ & $9.09$ & $32.73$ & $0.91$ & $29.09$ \\
    DINOv3 & $17.27$ & $6.36$ & $11.82$ & $28.18$ & $4.55$ & $23.64$ \\
    \appendixmodelgroup{7}{ViT-L/16}
    MAE & $16.36$ & $3.64$ & $11.82$ & $21.82$ & $2.73$ & $20.00$ \\
    iBOT (1K teacher) & $7.27$ & $1.82$ & $9.09$ & $23.64$ & $2.73$ & $27.27$ \\
    iBOT (22K student) & $8.18$ & $0.91$ & $5.45$ & $29.09$ & $1.82$ & $24.55$ \\
    MSN-G & $16.36$ & $2.73$ & $11.82$ & $29.09$ & $0.91$ & $30.00$ \\
    DINOv3 & $13.64$ & $4.55$ & $12.73$ & $26.36$ & $3.64$ & $25.45$ \\
    \appendixmodelgroup{7}{Local feature matching}
    SIFT + RANSAC & \bestresult{69.56}{} & \bestresult{32.05}{} & \bestresult{69.49}{} & $42.76$ & \bestresult{31.58}{} & $44.19$ \\
    \bottomrule
  \end{resulttabular}
  \appendixtablenote{An arrow gives the query and candidate magnifications ($\times$), in that order. Each of the 110 specimens serves once as the query against 110 candidate specimens per direction. Blue shading and bold type mark the highest reported value in each column, including ties. For Random, MSN-W, and MSN-GW, values are the mean $\pm$ sample standard deviation across three seeds. The other encoders use one checkpoint each. SIFT + RANSAC uses no checkpoint.}
\end{appendixresulttable}

\begin{appendixresulttable}{ArchiWood \textbf{Top-5} Accuracy (\%) for cross-magnification specimen retrieval in the \textbf{Transverse plane}.}{tab:app-archiwood-transverse-top5}
  \begin{resulttabular}{6}
    \toprule
    Method & $40\!\to\!100$ & $40\!\to\!200$ & $100\!\to\!40$ & $100\!\to\!200$ & $200\!\to\!40$ & $200\!\to\!100$ \\
    \appendixmodelgroup{7}{ViT-S/16}
    MoCo~v3 & $37.27$ & $9.09$ & $30.91$ & $50.91$ & $9.09$ & $49.09$ \\
    MAE & $39.09$ & $11.82$ & $46.36$ & $47.27$ & $10.00$ & $45.45$ \\
    iBOT & $21.82$ & $9.09$ & $20.00$ & $50.91$ & $7.27$ & $52.73$ \\
    MSN-G & $18.18$ & $7.27$ & $20.00$ & $55.45$ & $5.45$ & $60.91$ \\
    DINOv3 & $33.64$ & $10.00$ & $32.73$ & $52.73$ & $10.00$ & $51.82$ \\
    MSN-W & \bestresult{81.52}{4.48} & $36.36 \pm 7.44$ & \bestresult{76.67}{1.89} & \bestresult{75.76}{2.29} & $35.45 \pm 3.96$ & \bestresult{74.85}{0.52} \\
    MSN-GW & $70.00 \pm 3.64$ & $34.24 \pm 3.19$ & $65.15 \pm 4.10$ & $70.61 \pm 5.91$ & $30.61 \pm 1.89$ & $65.76 \pm 8.25$ \\
    MSN-GW800 & $55.45$ & $24.55$ & $49.09$ & $58.18$ & $23.64$ & $56.36$ \\
    Random & $24.85 \pm 0.52$ & $20.30 \pm 1.39$ & $23.94 \pm 2.10$ & $27.58 \pm 1.39$ & $16.97 \pm 1.89$ & $26.06 \pm 1.39$ \\
    \appendixmodelgroup{7}{ViT-B/16}
    MoCo~v3 & $35.45$ & $10.00$ & $39.09$ & $54.55$ & $9.09$ & $48.18$ \\
    MAE & $39.09$ & $13.64$ & $39.09$ & $50.00$ & $14.55$ & $39.09$ \\
    iBOT (1K teacher) & $30.91$ & $6.36$ & $22.73$ & $56.36$ & $7.27$ & $57.27$ \\
    iBOT (22K student) & $17.27$ & $5.45$ & $16.36$ & $47.27$ & $5.45$ & $48.18$ \\
    MSN-G & $27.27$ & $6.36$ & $21.82$ & $59.09$ & $7.27$ & $60.91$ \\
    DINOv3 & $47.27$ & $20.00$ & $29.09$ & $58.18$ & $9.09$ & $49.09$ \\
    \appendixmodelgroup{7}{ViT-L/16}
    MAE & $39.09$ & $13.64$ & $32.73$ & $46.36$ & $13.64$ & $41.82$ \\
    iBOT (1K teacher) & $25.45$ & $10.00$ & $31.82$ & $48.18$ & $9.09$ & $61.82$ \\
    iBOT (22K student) & $20.91$ & $13.64$ & $10.91$ & $51.82$ & $4.55$ & $48.18$ \\
    MSN-G & $33.64$ & $10.00$ & $28.18$ & $48.18$ & $4.55$ & $52.73$ \\
    DINOv3 & $32.73$ & $12.73$ & $20.00$ & $55.45$ & $11.82$ & $50.91$ \\
    \appendixmodelgroup{7}{Local feature matching}
    SIFT + RANSAC & $71.53$ & \bestresult{37.15}{} & $71.34$ & $47.19$ & \bestresult{37.39}{} & $47.50$ \\
    \bottomrule
  \end{resulttabular}
  \appendixtablenote{An arrow gives the query and candidate magnifications ($\times$), in that order. Each of the 110 specimens serves once as the query against 110 candidate specimens per direction. Blue shading and bold type mark the highest reported value in each column, including ties. For Random, MSN-W, and MSN-GW, values are the mean $\pm$ sample standard deviation across three seeds. The other encoders use one checkpoint each. SIFT + RANSAC uses no checkpoint.}
\end{appendixresulttable}

\begin{appendixresulttable}{ArchiWood \textbf{Top-1} Accuracy (\%) for cross-magnification specimen retrieval in the \textbf{Radial plane}.}{tab:app-archiwood-radial-top1}
  \begin{resulttabular}{6}
    \toprule
    Method & $40\!\to\!100$ & $40\!\to\!200$ & $100\!\to\!40$ & $100\!\to\!200$ & $200\!\to\!40$ & $200\!\to\!100$ \\
    \appendixmodelgroup{7}{ViT-S/16}
    MoCo~v3 & $25.45$ & $2.73$ & $16.36$ & $28.18$ & $2.73$ & $29.09$ \\
    MAE & $20.91$ & $5.45$ & $11.82$ & $15.45$ & $2.73$ & $15.45$ \\
    iBOT & $20.00$ & $2.73$ & $20.91$ & $30.00$ & $1.82$ & $26.36$ \\
    MSN-G & $27.27$ & $1.82$ & $21.82$ & $26.36$ & $3.64$ & $30.00$ \\
    DINOv3 & $16.36$ & $3.64$ & $13.64$ & $21.82$ & $3.64$ & $24.55$ \\
    MSN-W & $18.48 \pm 0.52$ & $5.45 \pm 0.91$ & $17.27 \pm 5.45$ & $30.00 \pm 2.73$ & $6.36 \pm 3.28$ & $30.61 \pm 4.67$ \\
    MSN-GW & $22.73 \pm 2.41$ & $5.45 \pm 1.57$ & $25.15 \pm 5.25$ & $22.42 \pm 4.48$ & $6.67 \pm 1.39$ & $25.76 \pm 1.39$ \\
    MSN-GW800 & $21.82$ & $3.64$ & $18.18$ & $18.18$ & $3.64$ & $20.00$ \\
    Random & $7.27 \pm 0.91$ & $5.76 \pm 1.05$ & $7.58 \pm 1.39$ & $5.15 \pm 1.05$ & $5.15 \pm 0.52$ & $3.64 \pm 0.91$ \\
    \appendixmodelgroup{7}{ViT-B/16}
    MoCo~v3 & $28.18$ & $0.00$ & $18.18$ & $30.00$ & $1.82$ & $27.27$ \\
    MAE & $27.27$ & $4.55$ & $21.82$ & $23.64$ & $3.64$ & $18.18$ \\
    iBOT (1K teacher) & $34.55$ & $2.73$ & $18.18$ & $30.91$ & $2.73$ & $32.73$ \\
    iBOT (22K student) & $18.18$ & $4.55$ & $14.55$ & $22.73$ & $0.91$ & $30.91$ \\
    MSN-G & $28.18$ & $2.73$ & $23.64$ & $30.00$ & $1.82$ & $27.27$ \\
    DINOv3 & $21.82$ & $5.45$ & $14.55$ & $17.27$ & $6.36$ & $18.18$ \\
    \appendixmodelgroup{7}{ViT-L/16}
    MAE & $24.55$ & $6.36$ & $15.45$ & $23.64$ & $8.18$ & $19.09$ \\
    iBOT (1K teacher) & $34.55$ & $4.55$ & $19.09$ & $32.73$ & $1.82$ & $25.45$ \\
    iBOT (22K student) & $15.45$ & $2.73$ & $12.73$ & $18.18$ & $1.82$ & $13.64$ \\
    MSN-G & $29.09$ & $0.91$ & $22.73$ & $29.09$ & $1.82$ & $29.09$ \\
    DINOv3 & $20.91$ & $1.82$ & $18.18$ & $6.36$ & $0.00$ & $8.18$ \\
    \appendixmodelgroup{7}{Local feature matching}
    SIFT + RANSAC & \bestresult{46.31}{} & \bestresult{21.73}{} & \bestresult{46.44}{} & \bestresult{45.78}{} & \bestresult{21.76}{} & \bestresult{46.05}{} \\
    \bottomrule
  \end{resulttabular}
  \appendixtablenote{An arrow gives the query and candidate magnifications ($\times$), in that order. Each of the 110 specimens serves once as the query against 110 candidate specimens per direction. Blue shading and bold type mark the highest reported value in each column, including ties. For Random, MSN-W, and MSN-GW, values are the mean $\pm$ sample standard deviation across three seeds. The other encoders use one checkpoint each. SIFT + RANSAC uses no checkpoint.}
\end{appendixresulttable}

\begin{appendixresulttable}{ArchiWood \textbf{Top-5} Accuracy (\%) for cross-magnification specimen retrieval in the \textbf{Radial plane}.}{tab:app-archiwood-radial-top5}
  \begin{resulttabular}{6}
    \toprule
    Method & $40\!\to\!100$ & $40\!\to\!200$ & $100\!\to\!40$ & $100\!\to\!200$ & $200\!\to\!40$ & $200\!\to\!100$ \\
    \appendixmodelgroup{7}{ViT-S/16}
    MoCo~v3 & $46.36$ & $12.73$ & $38.18$ & $52.73$ & $12.73$ & $52.73$ \\
    MAE & $47.27$ & $22.73$ & $32.73$ & $37.27$ & $11.82$ & $28.18$ \\
    iBOT & $48.18$ & $13.64$ & $40.00$ & $55.45$ & $10.91$ & $50.91$ \\
    MSN-G & $52.73$ & $12.73$ & $43.64$ & $56.36$ & $16.36$ & $48.18$ \\
    DINOv3 & $41.82$ & $13.64$ & $28.18$ & $45.45$ & $10.91$ & $46.36$ \\
    MSN-W & $39.39 \pm 3.19$ & $17.27 \pm 2.41$ & $46.67 \pm 6.45$ & $56.36 \pm 1.82$ & $18.48 \pm 1.39$ & \bestresult{58.48}{1.89} \\
    MSN-GW & $40.00 \pm 1.82$ & $17.27 \pm 1.57$ & $50.61 \pm 5.25$ & $39.09 \pm 0.00$ & $22.12 \pm 3.78$ & $44.85 \pm 4.58$ \\
    MSN-GW800 & $41.82$ & $13.64$ & $40.00$ & $36.36$ & $16.36$ & $44.55$ \\
    Random & $23.33 \pm 1.89$ & $14.24 \pm 0.52$ & $27.58 \pm 1.39$ & $17.27 \pm 0.91$ & $16.67 \pm 0.52$ & $17.88 \pm 2.62$ \\
    \appendixmodelgroup{7}{ViT-B/16}
    MoCo~v3 & $51.82$ & $14.55$ & $47.27$ & $52.73$ & $10.91$ & $50.91$ \\
    MAE & $51.82$ & $17.27$ & \bestresult{55.45}{} & $42.73$ & $16.36$ & $38.18$ \\
    iBOT (1K teacher) & \bestresult{60.00}{} & $12.73$ & $51.82$ & \bestresult{57.27}{} & $14.55$ & $58.18$ \\
    iBOT (22K student) & $48.18$ & $10.91$ & $37.27$ & $45.45$ & $14.55$ & $50.91$ \\
    MSN-G & $56.36$ & $10.00$ & $45.45$ & $53.64$ & $13.64$ & $46.36$ \\
    DINOv3 & $40.91$ & $14.55$ & $40.00$ & $39.09$ & $17.27$ & $40.00$ \\
    \appendixmodelgroup{7}{ViT-L/16}
    MAE & $49.09$ & $22.73$ & $37.27$ & $46.36$ & $12.73$ & $41.82$ \\
    iBOT (1K teacher) & $58.18$ & $16.36$ & $46.36$ & $55.45$ & $13.64$ & $54.55$ \\
    iBOT (22K student) & $40.91$ & $13.64$ & $32.73$ & $40.91$ & $14.55$ & $36.36$ \\
    MSN-G & $53.64$ & $13.64$ & $51.82$ & $51.82$ & $13.64$ & $50.91$ \\
    DINOv3 & $39.09$ & $9.09$ & $32.73$ & $23.64$ & $7.27$ & $22.73$ \\
    \appendixmodelgroup{7}{Local feature matching}
    SIFT + RANSAC & $50.57$ & \bestresult{25.48}{} & $50.85$ & $49.94$ & \bestresult{27.17}{} & $48.89$ \\
    \bottomrule
  \end{resulttabular}
  \appendixtablenote{An arrow gives the query and candidate magnifications ($\times$), in that order. Each of the 110 specimens serves once as the query against 110 candidate specimens per direction. Blue shading and bold type mark the highest reported value in each column, including ties. For Random, MSN-W, and MSN-GW, values are the mean $\pm$ sample standard deviation across three seeds. The other encoders use one checkpoint each. SIFT + RANSAC uses no checkpoint.}
\end{appendixresulttable}

\begin{appendixresulttable}{ArchiWood \textbf{Top-1} Accuracy (\%) for cross-magnification specimen retrieval in the \textbf{Tangential plane}.}{tab:app-archiwood-tangential-top1}
  \begin{resulttabular}{6}
    \toprule
    Method & $40\!\to\!100$ & $40\!\to\!200$ & $100\!\to\!40$ & $100\!\to\!200$ & $200\!\to\!40$ & $200\!\to\!100$ \\
    \appendixmodelgroup{7}{ViT-S/16}
    MoCo~v3 & $7.27$ & $2.73$ & $10.00$ & $13.64$ & $3.64$ & $22.73$ \\
    MAE & $14.55$ & $7.27$ & $10.00$ & $20.91$ & $3.64$ & $16.36$ \\
    iBOT & $11.82$ & $1.82$ & $4.55$ & $30.00$ & $1.82$ & $31.82$ \\
    MSN-G & $8.18$ & $2.73$ & $7.27$ & $27.27$ & $0.91$ & $27.27$ \\
    DINOv3 & $9.09$ & $4.55$ & $13.64$ & $23.64$ & $0.91$ & $28.18$ \\
    MSN-W & $52.42 \pm 0.52$ & $13.03 \pm 2.29$ & $56.67 \pm 3.78$ & $33.94 \pm 1.89$ & $13.64 \pm 1.82$ & \bestresult{43.94}{7.73} \\
    MSN-GW & \bestresult{53.94}{3.44} & \bestresult{13.64}{3.28} & \bestresult{60.61}{6.19} & $33.94 \pm 5.17$ & \bestresult{16.97}{4.30} & $37.27 \pm 6.36$ \\
    MSN-GW800 & $40.91$ & $7.27$ & $40.91$ & $27.27$ & $11.82$ & $28.18$ \\
    Random & $7.27 \pm 0.00$ & $3.94 \pm 0.52$ & $6.67 \pm 1.05$ & $5.15 \pm 0.52$ & $4.85 \pm 1.05$ & $6.36 \pm 0.91$ \\
    \appendixmodelgroup{7}{ViT-B/16}
    MoCo~v3 & $11.82$ & $3.64$ & $8.18$ & $17.27$ & $1.82$ & $27.27$ \\
    MAE & $9.09$ & $5.45$ & $7.27$ & $17.27$ & $0.91$ & $16.36$ \\
    iBOT (1K teacher) & $7.27$ & $1.82$ & $6.36$ & $24.55$ & $0.91$ & $35.45$ \\
    iBOT (22K student) & $10.00$ & $1.82$ & $12.73$ & $22.73$ & $0.91$ & $31.82$ \\
    MSN-G & $10.00$ & $4.55$ & $12.73$ & $31.82$ & $3.64$ & $28.18$ \\
    DINOv3 & $14.55$ & $3.64$ & $13.64$ & $23.64$ & $2.73$ & $19.09$ \\
    \appendixmodelgroup{7}{ViT-L/16}
    MAE & $11.82$ & $7.27$ & $7.27$ & $18.18$ & $2.73$ & $15.45$ \\
    iBOT (1K teacher) & $10.00$ & $2.73$ & $8.18$ & $28.18$ & $1.82$ & $27.27$ \\
    iBOT (22K student) & $11.82$ & $5.45$ & $8.18$ & $23.64$ & $1.82$ & $27.27$ \\
    MSN-G & $16.36$ & $4.55$ & $12.73$ & $19.09$ & $0.91$ & $22.73$ \\
    DINOv3 & $11.82$ & $6.36$ & $9.09$ & $22.73$ & $2.73$ & $14.55$ \\
    \appendixmodelgroup{7}{Local feature matching}
    SIFT + RANSAC & $50.18$ & $9.51$ & $49.88$ & \bestresult{35.12}{} & $8.84$ & $34.74$ \\
    \bottomrule
  \end{resulttabular}
  \appendixtablenote{An arrow gives the query and candidate magnifications ($\times$), in that order. Each of the 110 specimens serves once as the query against 110 candidate specimens per direction. Blue shading and bold type mark the highest reported value in each column, including ties. For Random, MSN-W, and MSN-GW, values are the mean $\pm$ sample standard deviation across three seeds. The other encoders use one checkpoint each. SIFT + RANSAC uses no checkpoint.}
\end{appendixresulttable}

\begin{appendixresulttable}{ArchiWood \textbf{Top-5} Accuracy (\%) for cross-magnification specimen retrieval in the \textbf{Tangential plane}.}{tab:app-archiwood-tangential-top5}
  \begin{resulttabular}{6}
    \toprule
    Method & $40\!\to\!100$ & $40\!\to\!200$ & $100\!\to\!40$ & $100\!\to\!200$ & $200\!\to\!40$ & $200\!\to\!100$ \\
    \appendixmodelgroup{7}{ViT-S/16}
    MoCo~v3 & $28.18$ & $10.00$ & $32.73$ & $47.27$ & $10.91$ & $51.82$ \\
    MAE & $30.00$ & $22.73$ & $30.91$ & $40.00$ & $10.91$ & $42.73$ \\
    iBOT & $23.64$ & $8.18$ & $23.64$ & $55.45$ & $6.36$ & $63.64$ \\
    MSN-G & $30.91$ & $9.09$ & $29.09$ & $57.27$ & $8.18$ & $52.73$ \\
    DINOv3 & $31.82$ & $11.82$ & $30.91$ & $50.00$ & $10.00$ & $50.00$ \\
    MSN-W & \bestresult{83.03}{2.78} & $36.36 \pm 4.81$ & \bestresult{83.64}{3.64} & \bestresult{57.58}{4.67} & \bestresult{39.70}{2.10} & \bestresult{71.52}{4.10} \\
    MSN-GW & $80.61 \pm 3.19$ & \bestresult{37.88}{1.89} & $83.03 \pm 2.29$ & $57.27 \pm 5.45$ & $38.48 \pm 2.10$ & $61.21 \pm 8.15$ \\
    MSN-GW800 & $60.00$ & $22.73$ & $58.18$ & $47.27$ & $24.55$ & $49.09$ \\
    Random & $20.61 \pm 1.39$ & $14.55 \pm 0.91$ & $25.15 \pm 1.89$ & $22.42 \pm 2.10$ & $13.64 \pm 1.57$ & $19.09 \pm 2.41$ \\
    \appendixmodelgroup{7}{ViT-B/16}
    MoCo~v3 & $29.09$ & $8.18$ & $31.82$ & $44.55$ & $10.91$ & $52.73$ \\
    MAE & $26.36$ & $10.91$ & $29.09$ & $40.00$ & $12.73$ & $40.00$ \\
    iBOT (1K teacher) & $28.18$ & $10.91$ & $22.73$ & $52.73$ & $6.36$ & $63.64$ \\
    iBOT (22K student) & $25.45$ & $9.09$ & $25.45$ & $52.73$ & $7.27$ & $58.18$ \\
    MSN-G & $31.82$ & $11.82$ & $28.18$ & $56.36$ & $10.91$ & $56.36$ \\
    DINOv3 & $39.09$ & $18.18$ & $33.64$ & $42.73$ & $8.18$ & $49.09$ \\
    \appendixmodelgroup{7}{ViT-L/16}
    MAE & $34.55$ & $12.73$ & $28.18$ & $43.64$ & $13.64$ & $42.73$ \\
    iBOT (1K teacher) & $31.82$ & $11.82$ & $27.27$ & $53.64$ & $6.36$ & $55.45$ \\
    iBOT (22K student) & $33.64$ & $10.91$ & $27.27$ & $50.00$ & $8.18$ & $47.27$ \\
    MSN-G & $31.82$ & $10.91$ & $31.82$ & $49.09$ & $7.27$ & $45.45$ \\
    DINOv3 & $32.73$ & $14.55$ & $25.45$ & $50.00$ & $10.00$ & $40.00$ \\
    \appendixmodelgroup{7}{Local feature matching}
    SIFT + RANSAC & $54.29$ & $16.16$ & $53.12$ & $40.94$ & $14.18$ & $40.00$ \\
    \bottomrule
  \end{resulttabular}
  \appendixtablenote{An arrow gives the query and candidate magnifications ($\times$), in that order. Each of the 110 specimens serves once as the query against 110 candidate specimens per direction. Blue shading and bold type mark the highest reported value in each column, including ties. For Random, MSN-W, and MSN-GW, values are the mean $\pm$ sample standard deviation across three seeds. The other encoders use one checkpoint each. SIFT + RANSAC uses no checkpoint.}
\end{appendixresulttable}

\end{document}